\documentclass[final,3p,nopreprintline]{elsarticle}
\usepackage{iftex}
\ifPDFTeX
\usepackage[utf8]{inputenc}
\else
\usepackage{fontspec}
\fi
\usepackage[hyphens]{url}
\usepackage{amsmath,amssymb,amsthm,bm,mathtools}
\usepackage[linesnumbered,ruled]{algorithm2e}
\usepackage{booktabs,multirow,graphicx,float}
\usepackage[hidelinks]{hyperref}
\newtheorem{proposition}{Proposition}
\newtheorem{definition}{Definition}
\newtheorem{theorem}{Theorem}
\newtheorem{lemma}{Lemma}
\theoremstyle{remark}

\begin{document}
\begin{frontmatter}

\title{Graph-Regularized Cardinality-Constrained Orthogonal Semi-NMF for Clustering via Hard Thresholding and Retraction}

\author{Weifeng Yang}

\begin{abstract}
Matrix factorization (MF) is a powerful tool widely used for feature extraction. In this paper, we propose a novel graph-regularized cardinality-constrained orthogonal semi-nonnegative matrix factorization (GCOSNMF) method for clustering. Unlike most existing MF methods, which promote sparsity independently of cluster assignment structure,  GCOSNMF constructs a continuous relaxation of $\ell_{0}$-constrained K-means by imposing an $\ell_{0}$-norm constraint on the basis matrix and exact orthogonality on the sample representation. This formulation incorporates cluster assignment structure into sparse feature extraction to filter out redundant feature contributions and promote within-cluster compactness and between-cluster separation, thereby enhancing the discriminability of extracted features. GCOSNMF further employs graph regularization to preserve the intrinsic manifold structure of data, while orthogonality prevents factor rescaling from weakening the graph term. However, the $\ell_0$-norm and orthogonality constraints make the GCOSNMF problem nonconvex, nonsmooth, and NP-hard. To tackle these challenges, we propose a Proximal Alternating Hard-Thresholding and Retraction (PAHTR) algorithm, which provides a practical convergent scheme to solve the original GCOSNMF without relaxing the $\ell_{0}$-norm constraint or approximating the orthogonality constraint. Furthermore, even without imposing any boundedness assumption, we establish the unconditional global convergence of the entire sequence generated by PAHTR to a critical point and analyze the per-iteration computational complexity. Experimental results on six real-world benchmark datasets demonstrate that our method outperforms several state-of-the-art methods.
\end{abstract}

\end{frontmatter}

\section{Introduction}
With the advances of technology, real-world applications have increasingly generated data with high-dimensional representations, such as image data \cite{dosovitskiy2021image,he2022masked}, signal data \cite{baevski2020wav2vec,chen2022wavlm}, and electroencephalography (EEG) data \cite{craik2019deep,guetschel2024review}.
Redundancy and noise in high-dimensional data increase computational costs and obscure useful information, making it important to reduce redundancy and extract informative features \cite{hart2000pattern}.
Feature extraction addresses this problem by deriving an informative and compact representation from high-dimensional data, and matrix factorization (MF) is one widely used feature extraction tool.
MF decomposes a high-dimensional data matrix into two low-dimensional factor matrices to extract the latent features of data, thereby providing a powerful tool for dimensionality reduction and clustering \cite{lee1999learning,soleymanbaigi2025encoder,liu2025graph}.

To improve the feature extraction capability of MF for dimensionality reduction and clustering, sparse regularizations are commonly imposed on factor matrices to retain significant coefficients and filter out redundant coefficients and noise.
For example, \cite{kim2007sparse} proposed $\ell_1$-regularized sparse NMF (nonnegative MF), and \cite{deng2022graph} proposed graph-regularized sparse NMF with $\ell_1$-norm regularization.
Since the $\ell_0$-norm is the most intuitive representation of sparsity \cite{weston2003use}, and its constraint can directly control the cardinality of a factor, some researchers also proposed sparse MF methods that incorporate $\ell_0$-norm constraints into MF, e.g., \cite{peharz2012sparse} proposed sparse NMF with $\ell_0$-norm constraints to directly specify the number of active coefficients, \cite{wu2022co} proposed co-sparse NMF to control the numbers of nonzero elements in both factor matrices.
Moreover, since graph regularization can preserve the intrinsic manifold structure of data, there are also some graph-regularized sparse MF methods that incorporate the graph regularization into MF, e.g., \cite{wang2026graph,rhodes2025graph}.
Graph regularization has also been used to preserve document and word structure in NMF-based topic modeling \cite{majidi2026dual} and to learn cluster representations in deep symmetric NMF \cite{karami2026graph}.

In addition to directly controlling sparsity, to further improve the discriminability of extracted features for clustering, the learned representation should contain the cluster assignment structure of data. A normalized K-means indicator matrix has orthonormal columns, which provides a natural connection between exact orthogonality and cluster-oriented representation learning.
Consequently, some MF methods impose orthogonality on the factor matrices.
For example, \cite{ding2006orthogonal} proposed orthogonal nonnegative matrix tri-factorization for clustering, \cite{yoo2010orthogonal} proposed multiplicative updates on Stiefel manifolds for orthogonal nonnegative matrix tri-factorization, and \cite{li2026semignmfosv} proposed an MF method with orthogonal subspace variation, among other methods not detailed here due to space limitations \cite{wang2025gnmfosv,tang2021orthogonal,chen2024ognmfsc,li2025gnmfos,pompili2014two}.
These methods aim to relax the discrete entries of a normalized cluster-indicator matrix while seeking to retain exact orthogonality, thereby incorporating cluster assignment structure into feature extraction to enhance feature extraction ability.

However, most existing MF methods, including the MF methods mentioned above,  promote sparsity independently of cluster assignment structure, and the extracted sparse features are not necessarily suitable for clustering.
Sparse MF filters out redundant coefficients, but since the sparse coefficients are mainly selected by minimizing reconstruction error, this sparse feature extraction is separated from the cluster structure required by clustering and cannot jointly filter out redundant feature contributions and promote within-cluster compactness and between-cluster separation \cite{hoyer2004nonnegative,kim2007sparse,peharz2012sparse}.
Orthogonal MF incorporates cluster assignment structure into MF through exact orthogonality, but cannot directly specify the number of active coefficients \cite{chen2024ognmfsc}.
Therefore, existing MF methods have not provided a continuous relaxation of $\ell_0$-constrained K-means that unifies directly controlled basis sparsity and cluster assignment structure through exact orthogonality.

To overcome these drawbacks, we propose a novel graph-regularized cardinality-constrained orthogonal semi-nonnegative matrix factorization (GCOSNMF) method.
GCOSNMF constructs a continuous relaxation of $\ell_0$-constrained K-means by imposing an $\ell_0$-norm constraint on the basis matrix and exact orthogonality on the sample representation.
This formulation incorporates cluster assignment structure into sparse feature extraction to filter out redundant feature contributions and promote within-cluster compactness and between-cluster separation, thereby enhancing the discriminability of extracted features.
GCOSNMF further employs graph regularization to preserve the intrinsic manifold structure of data, while exact orthogonality prevents factor rescaling from weakening the graph term.

Nevertheless, the $\ell_0$-norm and orthogonality constraints make the GCOSNMF problem nonconvex, nonsmooth, and NP-hard.
More importantly, most existing methods, including those mentioned above, rely on penalty approximations or auxiliary-variable reformulations and cannot guarantee feasible iterates for the original problem.
To tackle these challenges, we propose a Proximal Alternating Hard-Thresholding and Retraction (PAHTR) algorithm, which provides a practical convergent scheme to directly solve the original GCOSNMF without relaxing the $\ell_0$-norm constraint or approximating the orthogonality constraint. Furthermore, even without imposing any boundedness assumption, we establish the unconditional global convergence of the entire sequence generated by PAHTR to a critical point and analyze its per-iteration computational complexity.

\subsection{Contributions}
The main contributions are summarized as follows.

(1) We propose a novel graph-regularized cardinality-constrained orthogonal semi-nonnegative matrix factorization (GCOSNMF) method, which constructs a continuous relaxation of $\ell_0$-constrained K-means by combining an $\ell_0$-norm constraint on the basis matrix with exact orthogonality on the sample representation.
This formulation incorporates cluster assignment structure into sparse feature extraction to filter out redundant feature contributions and promote within-cluster compactness and between-cluster separation, thereby improving the discriminability and quality of extracted features.
GCOSNMF also preserves the intrinsic manifold structure through graph regularization, whose effect cannot be weakened by reciprocal factor rescaling.

(2) We develop a Proximal Alternating Hard-Thresholding and Retraction (PAHTR) algorithm, which provides a practical and convergent scheme for directly solving the original GCOSNMF without relying on existing penalty approximations or reformulations with auxiliary variables.
Even without imposing any boundedness assumption, we also establish the unconditional global convergence of the entire sequence generated by PAHTR to a critical point and analyze its per-iteration computational complexity.

(3) We evaluate GCOSNMF on six real-world benchmark datasets.
The experimental results demonstrate the superior performance of GCOSNMF over state-of-the-art methods.
The convergence behavior and cluster-indicator subspace alignment further confirm the optimization and representation advantages of the proposed method. We also investigate the parameter sensitivity, wall-clock time, stationarity measure, and orthogonality error, reported in Section~\ref{experimentsection}.

\section{Notations and preliminaries}
\label{notationsection}
Let $\mathbb N$, $\mathbb R$, and $\mathbb R_+$ denote the sets of nonnegative integers, real numbers, and nonnegative real numbers, respectively.
For a matrix $A$, $A^\top$, $\operatorname{Tr}(A)$, $\|A\|_F$, and $\|A\|_0$ denote its transpose, trace, Frobenius norm, and number of nonzero elements, respectively.
$I_p$, $\mathbf 1_p$, and $A\succeq0$ denote the $p\times p$ identity matrix, the $p$-dimensional vector of ones, and that $A$ is positive semidefinite, respectively.

The notations used in this paper are summarized in Table \ref{notationtable}, and the relevant definitions are given below.

\begin{table}[t]
\centering
\belowrulesep=0pt\aboverulesep=0pt
\small
\setlength{\tabcolsep}{3pt}
\begin{tabular}{p{0.30\columnwidth}|p{0.63\columnwidth}}
\toprule
Notation & Definition\\
\midrule
$q$ & Neighbor number\\
$W,D,L\in\mathbb R^{n\times n}$ & Weight, degree, and graph Laplacian matrices\\

$\overline{\mathcal S}$ & $[n]\setminus\mathcal S$ for $\mathcal S\subseteq[n]$\\

$\operatorname{cut}(\mathcal S,\overline{\mathcal S})$
& $\sum_{i\in\mathcal S}\sum_{j\in\overline{\mathcal S}}W_{ij}$\\

$\left\{{x_{i}} \right\}^{n}_{i=1}$ & $\{x_{1}, x_{2},. . . . . . , x_{n}\}$ \\

$x_{(n)}$  & $\left\{{x_{i}} \right\}^{n}_{i=1}$ \\

$x^{k}_{i}$  & the $i$-th block of $\left\{{x_{i}} \right\}^{n}_{i=1}$ within the $k$-th outer loop\\

$\lceil a \rceil~(a\in \mathbb{R}_+)$ & $\lceil a \rceil := \min\{ n \in \mathbb{N} \mid n \geq a \}$ \\

$\mathcal C_s$ & $\{U:U\geq0,\ \|U\|_0\leq s\}$\\
$\mathcal M$ & $\mathrm{St}(n,c)=\{V:V^\top V=I_c\}$\\
$T_V\mathcal M$ & Tangent space of $\mathcal M$ at $V$\\
$[A]_+$ & Nonnegative part of the matrix\\
$\delta_{\mathcal S}$ & Indicator function of $\mathcal S$ \\

$\operatorname{sym}(A)$ & $\frac{A+A^\top}{2}$\\
$\operatorname{Retr}_{V}(\Xi)$ & Retraction at $V$ along $\Xi\in T_V\mathcal M$\\

\bottomrule
\end{tabular}
\caption{Summary of frequently used notations.}
\label{notationtable}
\vspace{-0.3cm}
\end{table}

\subsection{Definitions of norm}
Given a matrix $A \in \mathbb{R}^{m_{1}\times m_{2}}$, let $a_{i_{1} i_{2}}$ denote  the  ($i_{1},i_{2}$)-th component of $A$, then the Frobenius norm of $A$ is defined as
\begin{align}
   && & \|A\|_{F}:=\sqrt{\sum_{i_{1}=1}^{m_{1}}\sum_{i_{2}=1}^{m_{2}} a_{i_{1}i_{2}}^2}. \notag
\end{align}
Moreover, the $\ell_0$-norm of $A$ is defined as
\begin{align}
   && & \|A\|_{0}:=\sum_{i_{1}=1}^{m_{1}}\sum_{i_{2}=1}^{m_{2}} I(a_{i_{1}i_{2}}), \notag
\end{align}
where  the function $I(\cdot)$ is defined as
\begin{align}
&& & I(x)=\left\{
\begin{aligned}
0&,\quad x=0,  \\
1&,\quad else.
\end{aligned}
\right. \notag
\end{align}
Similarly, the $\ell_1$-norm of $A$ is defined as
\begin{align}
   && & \|A\|_{1}:=\sum_{i_{2}=1}^{m_{2}}\sum_{i_{1}=1}^{m_1} |a_{i_{1}i_{2}}|. \notag
\end{align}
For a nonempty set $\mathcal S$, its indicator function is defined as
\begin{align}
\delta_{\mathcal S}(x)=
\begin{cases}
0, & x\in\mathcal S,\\
+\infty, & x\notin\mathcal S.
\end{cases} \notag
\end{align}
We use the notation in Table~\ref{notationtable}.

\subsection{Mathematical definitions for nonconvex analysis}
We first introduce several basic definitions and properties used in the convergence analysis \cite{ciarlet2013linear,bolte2014proximal}.
\begin{definition}
Let $\mathcal X$ be a nonempty set.
A function $d:\mathcal X\times\mathcal X\rightarrow\mathbb R$
is a metric on $\mathcal X$ if

(i) $d(x,y)\geq0$, with equality if and only if $x=y$;

(ii) $d(x,y)=d(y,x)$;

(iii) $d(x,y)+d(y,z)\geq d(x,z)$,
$\forall x,y,z\in\mathcal X$.

Then $(\mathcal X,d)$ is called a metric space.
\label{metricdefinition}
\end{definition}

\begin{definition}
For $x\in\mathcal X$ and $\epsilon>0$, the open ball centered at $x$ is
\begin{align}
B(x,\epsilon)=\{y\in\mathcal X:d(x,y)<\epsilon\}. \notag
\end{align}
For a nonempty set $\mathcal S\subseteq\mathbb R^m$, the distance between $x$ and $\mathcal S$ is
\begin{align}
\operatorname{dist}(x,\mathcal S)
=\inf\{\|x-y\|:y\in\mathcal S\}. \notag
\end{align}
\label{distancedefinition}
\end{definition}

\begin{definition}
Let $\{x^k\}_{k\in\mathbb N}$ be a sequence. A point $x^*$ is an accumulation point of this sequence if there exists a subsequence $\{x^{k_j}\}$ satisfying $x^{k_j}\rightarrow x^*$. The set of all accumulation points is called the derived set of $\{x^k\}_{k\in\mathbb N}$.
\label{derivedsetdefinition}
\end{definition}

\begin{proposition}
The metric function is continuous with respect to the topology induced by the metric. A bounded closed set in a finite-dimensional space is compact, all norms on a finite-dimensional space are equivalent, and every finite-dimensional normed space is complete.
\label{finitedimensionalproperties}
\end{proposition}

\begin{definition}
A function $F:\mathbb R^m\rightarrow(-\infty,+\infty]$ is proper if $\operatorname{dom}F\neq\emptyset$, where
\begin{align}
\operatorname{dom}F=\{x\in\mathbb R^m:F(x)<+\infty\}. \notag
\end{align}
\label{properdefinition}
\end{definition}

\begin{definition}
A function $F:\mathbb R^m\rightarrow(-\infty,+\infty]$ is lower semicontinuous if, for every sequence $x^k\rightarrow x$,
\begin{align}
F(x)\leq\liminf_{k\rightarrow\infty}F(x^k). \notag
\end{align}
The function is coercive if $F(x)\rightarrow+\infty$ as $\|x\|\rightarrow\infty$.
\label{lowerdefinition}
\end{definition}

\begin{definition}
Let $F$ be a proper lower semicontinuous function. For $x\in\operatorname{dom}F$, its Fr\'{e}chet subdifferential is
\begin{align}
\widehat\partial F(x)=
\left\{u:\liminf_{\substack{y\rightarrow x\\y\neq x}}
\frac{F(y)-F(x)-\langle u,y-x\rangle}{\|y-x\|}\geq0\right\}. \notag
\end{align}
If $x\notin\operatorname{dom}F$, then $\widehat\partial F(x)=\emptyset$. The limiting subdifferential is
\begin{align}
\partial F(x)=\left\{u:
\begin{array}{l}
\exists\,x^k\rightarrow x,\ F(x^k)\rightarrow F(x),\\
\exists\,u^k\rightarrow u,\ u^k\in\widehat\partial F(x^k)
\end{array}\right\}. \notag
\end{align}
\label{subdifferentialdefinition}
\end{definition}

\begin{definition}
A point $x^*$ is a critical point of $F$ if $0\in\partial F(x^*)$. For a nonempty closed set $\mathcal S$, its limiting normal cone at $x\in\mathcal S$ is $N_{\mathcal S}(x)=\partial\delta_{\mathcal S}(x)$.
\label{criticaldefinition}
\end{definition}

\begin{proposition}
Let $F$ be a proper lower semicontinuous function. If $F$ has a local minimum at $x^*$, then $0\in\partial F(x^*)$. Moreover, if $g$ is continuously differentiable, then
\begin{align}
\partial(F+g)(x)=\partial F(x)+\nabla g(x),
\quad\forall x\in\operatorname{dom}F. \notag
\end{align}
\label{subdifferentialproperties}
\end{proposition}

\begin{definition}
Let $g:\mathcal X\rightarrow\mathbb R$, where $\mathcal X=\mathcal X_1\times\cdots\times\mathcal X_N$, and let $x_{\neq i}$ denote all blocks except the $i$-th block. We write $g\in\mathcal C_L^P(\mathcal X)$ if every block gradient is Lipschitz continuous on its block section and the full gradient is Lipschitz continuous on every bounded subset of $\mathcal X$. More precisely, for every block $i$, there exists $L_{\nabla_i g}>0$ such that
\begin{align}
\|\nabla_i g(x_{\neq i},y_i)-\nabla_i g(x_{\neq i},z_i)\|
\leq L_{\nabla_i g}\|y_i-z_i\|, \notag
\end{align}
and, for every bounded set $\mathcal B\subseteq\mathcal X$, there exists $L_{\nabla g,\mathcal B}>0$ such that
\begin{align}
\|\nabla g(x)-\nabla g(y)\|
\leq L_{\nabla g,\mathcal B}\|x-y\|,~ x,y\in\mathcal B. \notag
\end{align}
\label{blocklipschitzdefinition}
\end{definition}

\begin{proposition}
Let $g\in\mathcal C_L^P(\mathcal X)$. For any two points $x_i,y_i$ in the same block section whose connecting line segment remains in that section,
\begin{align}
g(x_{\neq i},y_i)
&\leq g(x_{\neq i},x_i)
+\langle\nabla_i g(x),y_i-x_i\rangle+\frac{L_{\nabla_i g}}{2}\|y_i-x_i\|^2. \notag
\end{align}
\label{descentproperty}
\end{proposition}

\begin{definition}
A function $\varphi:[0,\eta)\rightarrow\mathbb R_+$ is a desingularization function if

(i) $\varphi(0)=0$;

(ii) $\varphi$ is continuous on $[0,\eta)$, continuously differentiable on $(0,\eta)$, and
$\varphi'(s)>0$, $\forall s\in(0,\eta)$;

(iii) $\varphi$ is concave on $[0,\eta)$.
\label{desingularizationdefinition}
\end{definition}

\begin{definition}
Let $F$ be a proper lower semicontinuous function. The function $F$ has the Kurdyka--{\L}ojasiewicz property at $\bar x\in\operatorname{dom}(\partial F)$ if there exist $\eta\in(0,+\infty]$, a neighborhood $\mathcal U$ of $\bar x$, and a desingularization function $\varphi$ such that
\begin{align}
\varphi'(F(x)-F(\bar x))
\operatorname{dist}(0,\partial F(x))\geq1,\quad
\forall x\in\mathcal U:
F(\bar x)<F(x)<F(\bar x)+\eta. \notag
\end{align}
If $F$ has this property at $\bar x$,
$\forall\bar x\in\operatorname{dom}(\partial F)$,
then $F$ is a Kurdyka--{\L}ojasiewicz function.
\label{KLdefinition}
\end{definition}

\begin{proposition}
Let $\Omega\subseteq\operatorname{dom}(\partial F)$ be a compact set and let $F$ be a proper lower semicontinuous Kurdyka--{\L}ojasiewicz function that is constant on $\Omega$. Then there exist $\epsilon>0$, $\eta>0$, and a desingularization function $\varphi$ such that
\begin{align}
\varphi'(F(x)-F(\bar x))
\operatorname{dist}(0,\partial F(x))\geq1,\quad
\forall\bar x\in\Omega,\quad
\forall x:
\operatorname{dist}(x,\Omega)<\epsilon,\quad
F(\bar x)<F(x)<F(\bar x)+\eta. \notag
\end{align}
\label{uniformKLproperty}
\end{proposition}

\begin{definition}
A set is semi-algebraic if it is a finite union of sets defined by finitely many polynomial equalities and inequalities. A function is semi-algebraic if its graph is semi-algebraic. Every proper lower semicontinuous semi-algebraic function satisfies the Kurdyka--{\L}ojasiewicz property.
\label{semialgebraicdefinition}
\end{definition}

\subsection{Stiefel manifold and retraction}
Next, we introduce the Stiefel manifold and retraction used to update the sample representation \cite{absil2008optimization,absil2012projection}.
\begin{definition}
The Stiefel manifold is
\begin{align}
\mathrm{St}(n,c)=\{V\in\mathbb R^{n\times c}:V^\top V=I_c\}. \notag
\end{align}
For $V\in\mathcal M=\mathrm{St}(n,c)$, its tangent and normal spaces are
\begin{align}
T_V\mathcal M&=\{\Xi:V^\top\Xi+\Xi^\top V=0\}, \notag\\
N_V\mathcal M&=\{VS:S=S^\top\}. \notag
\end{align}
\label{stiefeldefinition}
\end{definition}

The orthogonal projection of $G$ onto $T_V\mathcal M$ is
\begin{align}
\operatorname{Proj}_{T_V\mathcal M}(G)
=G-V\operatorname{sym}(V^\top G). \label{supptangentprojection}
\end{align}
Therefore, for a differentiable function $f$ defined on $\mathcal M$, its Riemannian gradient is
\begin{align}
\operatorname{grad}f(V)
=\operatorname{Proj}_{T_V\mathcal M}(\nabla f(V)). \notag
\end{align}

\begin{definition}
Let $T\mathcal M=\{(V,\Xi):V\in\mathcal M,\ \Xi\in T_V\mathcal M\}$ be the tangent bundle of $\mathcal M$.
A smooth mapping $\operatorname{Retr}:T\mathcal M\rightarrow\mathcal M$ is a retraction if
\begin{align}
\operatorname{Retr}_V(0)=V,\qquad
\left.\frac{d}{dt}\operatorname{Retr}_V(t\Xi)\right|_{t=0}=\Xi,
\quad\forall(V,\Xi)\in T\mathcal M. \notag
\end{align}
\label{retractiondefinition}
\end{definition}

The polar retraction employed by PAHTR is
\begin{align}
\operatorname{Retr}_{V}(\Xi)=(V+\Xi)
\big((V+\Xi)^\top(V+\Xi)\big)^{-\frac{1}{2}}. \label{polar}
\end{align}
Consequently,
$V^k\in\mathcal M$ and $(V^k)^\top V^k=I_c$,
$\forall k\in\mathbb N$.

\subsection{Graph Laplacian regularization}
We construct a $q$-nearest-neighbor graph to preserve the local structure of data \cite{cai2011graph}. Let $W\in\mathbb R_+^{n\times n}$ be its symmetric weight matrix, let $D$ be the diagonal degree matrix with $D_{ii}=\sum_jW_{ij}$, and define the graph Laplacian as $L=D-W$.
\begin{align}
\operatorname{Tr}(V^\top LV)
=\frac{1}{2}\sum_{i,j=1}^{n}W_{ij}\|v_i-v_j\|_2^2,
\quad\forall V\in\mathbb R^{n\times c}. \label{suppgraphterm}
\end{align}
where $v_i^\top$ is the $i$-th row of $V$. Hence, minimizing this term encourages nearby samples to have similar representations. Moreover, $L$ is symmetric positive semidefinite. In the experiments, we use a symmetric binary five-nearest-neighbor graph shared by all applicable graph-regularized methods.

\section{Related work}

\subsection{Sparse MF}
\cite{lee1999learning} proposed NMF to learn parts-based representations, and \cite{ding2010convex} proposed Semi-NMF to extend NMF to mixed-sign data for clustering.
To filter out redundant coefficients and improve the quality of extracted features, \cite{hoyer2004nonnegative} introduced explicit sparseness constraints into NMF.
A representative sparse MF model can be expressed as follows.
\begin{align}
&&\min_{U,V}\quad
&\frac{1}{2}\|X-UV^\top\|_F^2
+\lambda\mathcal R(U) \notag\\
&&\mathrm{s.t.}\quad
&U\in\mathcal U,\quad V\in\mathcal V, \label{sparsemfmodel}
\end{align}
where $\mathcal U$ and $\mathcal V$ denote the feasible sets of the two factors, $\mathcal R(U)$ is a sparsity regularizer, and $\lambda\geq0$ is its regularization parameter.

The $\ell_0$-norm is the most intuitive representation of sparsity \cite{weston2003use,shi2022cardinality}, and its constraint can directly control the cardinality of a factor.
Consequently, \cite{peharz2012sparse} proposed a sparse NMF method with an $\ell_0$-norm constraint to directly specify the number of active coefficients.
However, this method learns sparse features mainly by minimizing the reconstruction error without explicitly incorporating cluster assignment structure.
The selected coefficients preserve data reconstruction without promoting within-cluster compactness and between-cluster separation, thereby reducing the discriminability of the extracted features.

\subsection{Orthogonal MF}
Orthogonal MF imposes orthogonality on one or both factors to incorporate cluster assignment structure into feature extraction.
A representative orthogonal MF model can be expressed as follows.
\begin{align}
&&\min_{U,V}\quad
&\frac{1}{2}\|X-UV^\top\|_F^2 \notag\\
&&\mathrm{s.t.}\quad
&U\in\mathcal U,\quad V^\top V=I_c. \label{orthogonalmfmodel}
\end{align}
Since a normalized cluster-indicator matrix has orthonormal columns, the orthogonality constraint incorporates cluster assignment structure into the learned representation, thereby promoting within-cluster compactness and between-cluster separation.
Based on this relation, graph and sparse structures have been incorporated into orthogonal MF to further improve clustering performance.
\cite{tang2021orthogonal} proposed orthogonal dual graph-regularized NMF to preserve the local structures of both data dimensions, and \cite{chen2024ognmfsc} proposed orthogonal graph-regularized NMF under sparse constraints for clustering, among other methods not detailed here due to space limitations \cite{wang2025gnmfosv,li2025gnmfos,li2026semignmfosv,ding2006orthogonal}.

However, most existing graph-regularized orthogonal MF methods do not directly solve the original model with the exact orthogonality constraint and cannot guarantee that the sample representation satisfies this constraint at every finite iteration. More importantly, the sparse MF and orthogonal MF methods mentioned above do not provide a continuous relaxation of $\ell_0$-constrained K-means that incorporates cluster assignment structure into directly controlled sparse feature extraction.

\section{The proposed GCOSNMF method}
\label{modelsection}
To overcome the above drawbacks and enhance the discriminability of extracted features, we impose an $\ell_0$-norm constraint on the basis matrix and exact orthogonality on the sample representation, thereby incorporating cluster assignment structure into sparse feature extraction through a continuous relaxation of $\ell_0$-constrained K-means.
We also introduce graph regularization to preserve the intrinsic manifold structure of data, while exact orthogonality fixes the factor scale and prevents rescaling from weakening the graph term.
This leads to our GCOSNMF method, as follows.
\begin{align}
\min_{U,V}\quad
 H(U,V):=&\frac{1}{2}\|X-UV^\top\|_F^2
 +\frac{\alpha}{2}\operatorname{Tr}(V^\top L V) \notag\\
\mathrm{s.t.}\quad
 U\geq0,&\quad \|U\|_0\leq s,\quad V^\top V=I_c, \label{model}
\end{align}
where $U\in\mathbb{R}_{+}^{d\times c}$ is the basis matrix, $V\in\mathbb{R}^{n\times c}$ is the sample representation, $s$ is the prescribed cardinality, and $\alpha\geq0$ is the graph parameter.
GCOSNMF is NP-hard because its rank-one graph-free special case is equivalent to nonnegative sparse principal component analysis \cite{asteris2014nonnegative}. The reduction is given in Lemma~\ref{nphardproposition}.

The following theorem presents the clustering and scale properties of GCOSNMF induced by exact orthogonality.
\begin{theorem}

\label{structurallemma}
Let $X\in\mathbb R_+^{d\times n}$, let $P\in\{0,1\}^{n\times c}$ be a K-means indicator matrix satisfying $P\mathbf{1}_c=\mathbf{1}_n$ and having no empty cluster, and let $C\in\mathbb{R}_{+}^{d\times c}$ contain the cluster centers with $\|C\|_0\leq s$.
Define $D_P=P^\top P$.

(\romannumeral1) Let $U=CD_P^{\frac{1}{2}}$ and $V=PD_P^{-\frac{1}{2}}$. Then $V^\top V=I_c$, $\|U\|_0=\|C\|_0$, and
\begin{align}
 \|X-UV^\top\|_F^2=\|X-CP^\top\|_F^2. \notag
\end{align}
When $\alpha=0$, Eq.~(\ref{model}) is a continuous relaxation of $\ell_0$-constrained K-means obtained by relaxing normalized indicator matrices to $\mathrm{St}(n,c)$.

(\romannumeral2) Let $p_j$ be the $j$-th column of $P$, let $n_j=p_j^\top p_j$, and let $\mathcal C_j=\{i:P_{ij}=1\}$. At the normalized indicator matrix $V=PD_P^{-\frac{1}{2}}$, we have
\begin{align}
 && &\operatorname{Tr}(V^\top LV)
 =\sum_{j=1}^{c}\frac{p_j^\top Lp_j}{n_j}
 =\sum_{j=1}^{c}
 \frac{\operatorname{cut}(\mathcal C_j,\overline{\mathcal C}_j)}
 {|\mathcal C_j|}. \notag
\end{align}

(\romannumeral3) For any feasible $(U,V)$ of Eq.~(\ref{model}), the reciprocal rescaling $(tU,\frac{V}{t})$ with $t>0$ is feasible only when $t=1$.
\end{theorem}

\begin{proof}
(\romannumeral1) Since every row of $P$ contains exactly one nonzero entry and no cluster is empty, $D_P=P^\top P$ is a positive diagonal matrix. From the definitions of $U$ and $V$ in Theorem \ref{structurallemma}, we have
\begin{align}
&&V^\top V
&=D_P^{-\frac{1}{2}}P^\top P D_P^{-\frac{1}{2}}
=I_c. \label{kmeansorthogonality}
\end{align}
Moreover, multiplication by the positive diagonal matrix $D_P^{\frac{1}{2}}$ only rescales the columns of $C$ and does not change their zero pattern. Thus,
\begin{align}
&& &\|U\|_0
=\|CD_P^{\frac{1}{2}}\|_0
=\|C\|_0. \label{kmeanscardinality}
\end{align}
From the definitions of $U$ and $V$, we also infer
\begin{align}
&&UV^\top
&=CD_P^{\frac{1}{2}}(PD_P^{-\frac{1}{2}})^\top \notag\\
&&&=CD_P^{\frac{1}{2}}D_P^{-\frac{1}{2}}P^\top
=CP^\top. \label{kmeansreconstruction}
\end{align}
Therefore, from Eq. (\ref{kmeansreconstruction}), we obtain
\begin{align}
&& &\|X-UV^\top\|_F^2
=\|X-CP^\top\|_F^2. \notag
\end{align}

Let
\begin{align}
&& &\mathcal P=\{PD_P^{-\frac{1}{2}}:
P\in\{0,1\}^{n\times c},~
P\mathbf 1_c=\mathbf 1_n,~
P^\top P\succ0\}. \notag
\end{align}
Eqs. (\ref{kmeansorthogonality}) and (\ref{kmeanscardinality}) yield
$\mathcal P\subsetneq\mathrm{St}(n,c)$ while preserving the cardinality constraint.
Hence, replacing the normalized indicator set $\mathcal P$ by
$\mathrm{St}(n,c)$ gives the stated continuous relaxation.
This means that Theorem \ref{structurallemma}(\romannumeral1) is true.

(\romannumeral2) Let $p_j$ be the $j$-th column of $P$, let $n_j=p_j^\top p_j$, and let $\mathcal C_j=\{i:P_{ij}=1\}$. Since the diagonal entries of $D_P$ are $n_1,\ldots,n_c$, we have
\begin{align}
&&\operatorname{Tr}(V^\top LV)
&=\operatorname{Tr}\left(D_P^{-\frac{1}{2}}P^\top LPD_P^{-\frac{1}{2}}\right) \notag\\
&&&=\sum_{j=1}^{c}\frac{p_j^\top Lp_j}{n_j}. \label{ratiocuttrace}
\end{align}
From the definitions of the graph Laplacian and graph cut in Table \ref{notationtable}, we infer
\begin{align}
&&p_j^\top Lp_j
&=\operatorname{cut}(\mathcal C_j,\overline{\mathcal C}_j). \notag
\end{align}
Therefore, Eq. (\ref{ratiocuttrace}) gives
\begin{align}
&&\operatorname{Tr}(V^\top LV)
&=\sum_{j=1}^{c}
\frac{\operatorname{cut}(\mathcal C_j,\overline{\mathcal C}_j)}
{|\mathcal C_j|}, \notag
\end{align}
which is the ratio-cut objective for the graph defined by $W$. This means that Theorem \ref{structurallemma}(\romannumeral2) is true.

(\romannumeral3) From the orthogonality constraint in Eq. (\ref{model}), we have
\begin{align}
&&\left(\frac{V}{t}\right)^\top\left(\frac{V}{t}\right)
&=\frac{1}{t^2}V^\top V
=\frac{I_c}{t^2},\quad\forall t\in(0,+\infty). \label{scaledorthogonality}
\end{align}
Moreover,
\begin{align}
&& &(tU)\left(\frac{V}{t}\right)^\top
=UV^\top. \notag
\end{align}
Hence, the reciprocal rescaling preserves the reconstruction term, whereas
\begin{align}
&& &\left(\frac{V}{t}\right)^\top\left(\frac{V}{t}\right)=I_c
\quad\text{if and only if}\quad t=1. \notag
\end{align}
This means that Theorem \ref{structurallemma}(\romannumeral3) is true.
\end{proof}

Theorem \ref{structurallemma}(\romannumeral1) shows that the $\ell_0$-norm constraint on the basis matrix and exact orthogonality on the sample representation jointly construct a continuous relaxation of $\ell_0$-constrained K-means, thereby integrating directly controlled sparsity and cluster assignment structure into feature extraction.
Theorem \ref{structurallemma}(\romannumeral2) further shows that the graph term reduces to the ratio-cut objective at normalized cluster-indicator matrices, making neighborhood preservation consistent with the clustering interpretation of GCOSNMF.
Theorem \ref{structurallemma}(\romannumeral3) shows that exact orthogonality fixes the factor scale and prevents rescaling from weakening the graph term without changing the reconstruction term.
More importantly, from Theorem \ref{structurallemma}, we know that exact orthogonality fixes the factor scale and allows the boundedness of the sequence generated by PAHTR to be derived from the descent of the objective function values, thereby enabling us to establish its unconditional global convergence without imposing any boundedness assumption.

\subsection{NP-hardness of GCOSNMF}
\begin{lemma}
GCOSNMF is NP-hard even when $c=1$ and $\alpha=0$.
\label{nphardproposition}
\end{lemma}
\begin{proof}
It is sufficient to consider the nontrivial instances with $X\neq0$ and $1\leq s\leq d$. Let $c=1$, $\alpha=0$, and write $V=v$ with $\|v\|_2=1$. Then Eq. (\ref{model}) reduces to
\begin{align}
&& \min_{u,v}\quad
&\frac{1}{2}\|X-uv^\top\|_F^2 \notag\\
&& \mathrm{s.t.}\quad
&u\geq0,~\|u\|_0\leq s,~\|v\|_2=1. \label{rankoneproblem}
\end{align}
Let $u$ be a nonzero feasible point.
Expanding the objective function in Eq. (\ref{rankoneproblem}) gives
\begin{align}
&& &\|X-uv^\top\|_F^2
=\|X\|_F^2+\|u\|_2^2-2u^\top Xv. \notag
\end{align}
From the Cauchy--Schwarz inequality, the optimal $v$ is $\frac{X^\top u}{\|X^\top u\|_2}$ when $X^\top u\neq0$. Therefore, after minimizing over $v$, Eq. (\ref{rankoneproblem}) is equivalent to minimizing
\begin{align}
&& &\|X\|_F^2+\|u\|_2^2-2\|X^\top u\|_2. \notag
\end{align}
Since $X\neq0$ and $s\geq1$, there exists a nonzero feasible $u$ that gives a smaller objective value than $u=0$. Let $u=t\bar u$, where $t\geq0$ and $\|\bar u\|_2=1$. We have
\begin{align}
&&\min_{t\geq0}\quad
\|X\|_F^2+t^2-2t\|X^\top\bar u\|_2
&=\min_{t\geq0}\quad
\|X\|_F^2+\left(t-\|X^\top\bar u\|_2\right)^2
-\|X^\top\bar u\|_2^2 \notag\\
&&&=\|X\|_F^2-\|X^\top\bar u\|_2^2, \notag
\end{align}
where the minimum is attained at $t=\|X^\top\bar u\|_2$. Thus, Eq. (\ref{rankoneproblem}) is equivalent to
\begin{align}
&& &\max_{\bar u\geq0,~\|\bar u\|_2=1,~\|\bar u\|_0\leq s}
\bar u^\top XX^\top\bar u. \label{nnsparsepca}
\end{align}
Eq. (\ref{nnsparsepca}) is the nonnegative sparse principal component analysis problem, which is NP-hard \cite{asteris2014nonnegative}. Therefore, the rank-one graph-free special case of GCOSNMF is NP-hard, and GCOSNMF is also NP-hard. This means that Lemma \ref{nphardproposition} is true.
\end{proof}

\section{The proposed PAHTR algorithm}
\label{algorithmsection}
Due to the nonconvex and nonsmooth nature of the $\ell_0$-norm constraint and the nonconvex nature of the orthogonality constraint, optimizing GCOSNMF is an NP-hard problem.
Existing penalty approximations and reformulations with auxiliary variables and other approximation methods cannot guarantee that the obtained solutions satisfy the original orthogonality constraints.
To tackle these challenges, we propose PAHTR, which provides a practical convergent scheme for directly solving the original GCOSNMF without relying on existing penalty approximations or reformulations with auxiliary variables.
This section presents the PAHTR updates. Section~\ref{convergencesection} proves their convergence and analyzes their per-iteration complexity.

\subsection{Optimization for GCOSNMF}
For Eq.~(\ref{model}), we first rewrite it into the following form.
\begin{align}
 \min_{U,V}\quad J(U,V)
 =H(U,V)+\delta_{\mathcal C_s}(U)+\delta_{\mathcal M}(V), \label{extendedmodel}
\end{align}
where $\delta_{\mathcal S}$ is the indicator function of a set $\mathcal S$.
Eq.~(\ref{extendedmodel}) is nonconvex and nonsmooth because $\delta_{\mathcal C_s}$ is nonconvex and nonsmooth and $\mathcal M$ is a nonconvex manifold.

\subsubsection{Update of the basis matrix}
Since $V^\top V=I_c$, the gradient of the smooth objective with respect to $U$ is $\nabla_U H(U,V)=U-XV, $ whose Lipschitz constant is one.
We employ the proximal linearization operator \cite{bolte2014proximal,yang2023accelerated} to update $U$.
Let $\mathcal{H}_s(A)$ retain the $s$ largest entries of $[A]_+=\max(A,0)$ and set all other entries to zero.
Given a step factor $r>1$, the update of $U$ is
\begin{align}
 U^{k+1}=\mathcal{H}_s\left(U^k-\frac{1}{r}
 (U^k-XV^k)\right). \label{uupdate}
\end{align}
This is the exact solution of the proximal subproblem and directly satisfies $U^{k+1}\geq0$ and $\|U^{k+1}\|_0\leq s$.

\subsubsection{Update of the sample representation}
For fixed $U^{k+1}$, terms independent of $V$ can be removed, giving
\begin{align}
 \phi_k(V)=-\operatorname{Tr}(V^\top X^\top U^{k+1})
 +\frac{\alpha}{2}\operatorname{Tr}(V^\top LV). \label{vobjective}
\end{align}
The orthogonal projection of a matrix $G$ onto $T_V\mathcal M$ is
\begin{align}
\operatorname{Proj}_{T_V\mathcal M}(G)
=G-V\operatorname{sym}(V^\top G). \label{tangentprojection}
\end{align}
Consequently, the Euclidean and Riemannian gradients of $\phi_k$ are
\begin{align}
 \nabla\phi_k(V^k)&=\alpha LV^k-X^\top U^{k+1}, \notag\\
 \operatorname{grad}\phi_k(V^k)
 &=\operatorname{Proj}_{T_{V^k}\mathcal M}
 \left(\nabla\phi_k(V^k)\right) \notag\\
 &=\nabla\phi_k(V^k)
 -V^k\operatorname{sym}((V^k)^\top\nabla\phi_k(V^k)). \label{vgradient}
\end{align}
where $\operatorname{sym}(A)=\frac{A+A^\top}{2}$.
Let $\widehat L\geq\|L\|_2$, $0<\theta<1$, and $\eta_{\max}>0$. We explicitly set
\begin{align}
 && &\eta_k=\min\left\{\eta_{\max},
 \frac{\theta}{\|\nabla\phi_k(V^k)\|_F+\alpha\widehat L}\right\}. \label{stepsize}
\end{align}
If $\|\nabla\phi_k(V^k)\|_F+\alpha\widehat L=0$, we set $\eta_k=\eta_{\max}$.
We take a tangent step $Y^k=V^k-\eta_k\operatorname{grad}\phi_k(V^k)$ and then use polar retraction
\begin{align}
 && &V^{k+1}=\operatorname{Retr}_{V^k}(-\eta_k\operatorname{grad}\phi_k(V^k))
 =Y^k((Y^k)^\top Y^k)^{-\frac{1}{2}}. \label{vupdate}
\end{align}
The polar retraction in Eq.~(\ref{vupdate}) has a closed form and maps the tangent step back to $\mathrm{St}(n,c)$, thereby maintaining exact orthogonality at every iteration.

Based on Eqs.~(\ref{uupdate})--(\ref{vupdate}), we present PAHTR for directly solving the original GCOSNMF (Algorithm \ref{PAHTR}).

\begin{algorithm}[t]
\caption{PAHTR for solving GCOSNMF}
\label{PAHTR}
\KwIn{$X$, $c$, $s$, $\alpha$, $r>1$, $q$, $0<\theta<1$, and $\eta_{\max}>0$.}
\KwOut{$U$ and $V$.}

Construct $L$, choose $\widehat L\geq\|L\|_2$, and initialize $U^0\in\mathcal C_s$ and $V^0\in\mathrm{St}(n,c)$.

\For{$k=0,1,\ldots$}{

Update $U^{k+1}$ by Eq.~(\ref{uupdate}).

Compute $\operatorname{grad}\phi_k(V^k)$ by Eq.~(\ref{vgradient}).

Compute $\eta_k$ by Eq.~(\ref{stepsize}).

Update $V^{k+1}$ by Eq.~(\ref{vupdate}).

Stop if $\frac{\|U^{k+1}-U^k\|_F^2+\|V^{k+1}-V^k\|_F^2}{\max\{1,\|U^k\|_F^2+\|V^k\|_F^2\}} \leq\epsilon$.
}
\end{algorithm}

\subsection{Properties of the PAHTR block updates}
\begin{lemma}
\label{blockupdatelemma}
Let $V^k\in\mathcal M$, $\eta_k>0$, and
\begin{align}
&& &V^{k+1}=\operatorname{Retr}_{V^k}
\left(-\eta_k\operatorname{grad}\phi_k(V^k)\right).
\notag
\end{align}
Then $V^{k+1}\in\mathcal M$ and
\begin{align}
&& &\left\langle \operatorname{grad}\phi_k(V^k),V^{k+1}-V^k\right\rangle
+\frac{1}{2\eta_k}\|V^{k+1}-V^k\|_F^2\leq0.
\label{vprojectionineqnew}
\end{align}
\end{lemma}
\begin{proof}
Since $\operatorname{grad}\phi_k(V^k)\in T_{V^k}\mathcal M$, tangency and
$Y^k=V^k-\eta_k\operatorname{grad}\phi_k(V^k)$ give
\begin{align}
&&(Y^k)^\top Y^k
&=I_c+\eta_k^2\left(\operatorname{grad}\phi_k(V^k)\right)^\top
\operatorname{grad}\phi_k(V^k)\succ0. \notag
\end{align}
Thus, the polar factor is well defined and $V^{k+1}\in\mathcal M$.
Moreover, $V^{k+1}$ is the metric projection of $Y^k$ onto $\mathcal M$.
Since $V^k\in\mathcal M$, we have
\begin{align}
&& &\|V^{k+1}-Y^k\|_F^2
\leq\|V^k-Y^k\|_F^2. \notag
\end{align}
Substitution of $Y^k$ and expansion give Eq. (\ref{vprojectionineqnew}).
This means that Lemma \ref{blockupdatelemma} is true.
\end{proof}

\section{Convergence analysis}
\label{convergencesection}
To simplify the convergence analysis, we define the sequence generated by Algorithm \ref{PAHTR} as $z^k=(U^k,V^k)$.
Our analysis combines limiting variational analysis for the cardinality constraint and Riemannian geometry for the orthogonality constraint to establish the convergence of the entire generated sequence.

We first establish sufficient descent and construct a specific limiting subgradient satisfying the relative-error bound. We then use finite-dimensional compactness and the uniform Kurdyka--{\L}ojasiewicz property to prove the finite-length property and the convergence of the entire sequence.

\subsection{Monotonic convergence}
We first prove the monotonic convergence of Algorithm \ref{PAHTR}.
\begin{theorem}
\label{descenttheorem}
Let $\{z^k\}_{k\in\mathbb N}$ be a sequence generated by Algorithm \ref{PAHTR}.

(\romannumeral1) $\{J(z^k)\}$ is nonincreasing and there exists a positive constant $\rho$ such that
\begin{align}
 J(z^{k+1})\leq J(z^k)
 -\rho\|z^{k+1}-z^k\|_F^2,\quad\forall k\in\mathbb N. \label{descent}
\end{align}

(\romannumeral2) We have $\lim_{k\rightarrow\infty}\|z^{k+1}-z^k\|_F=0$.
\end{theorem}

\begin{proof}
(\romannumeral1) The update in Eq. (\ref{uupdate}) is the global solution. Since $U^k\in\mathcal C_s$, we have
\begin{align}
&& &\left\langle\nabla_UH(U^k,V^k),U^{k+1}-U^k\right\rangle
+\frac{r}{2}\|U^{k+1}-U^k\|_F^2\leq0. \label{uoptimalitynew}
\end{align}
We know that the Lipschitz constant of $\nabla_UH(U,V^k)$ is one. Thus, from Proposition \ref{descentproperty}, we have
\begin{align}
&&H(U^{k+1},V^k)
&\leq H(U^k,V^k)
+\left\langle\nabla_UH(U^k,V^k),U^{k+1}-U^k\right\rangle +\frac{1}{2}\|U^{k+1}-U^k\|_F^2. \label{udescenteqnew}
\end{align}
Adding Eq. (\ref{uoptimalitynew}) and Eq. (\ref{udescenteqnew}) gives
\begin{align}
&&H(U^{k+1},V^k)
&\leq H(U^k,V^k)
-\frac{r-1}{2}\|U^{k+1}-U^k\|_F^2. \label{udescentnew}
\end{align}

Next, we prove the descent property of the $V$ update. Let
\begin{align}
&& &S^k=\operatorname{sym}((V^k)^\top\nabla\phi_k(V^k)). \notag
\end{align}
From Lemma \ref{blockupdatelemma}, we have
\begin{align}
&& &\left\langle\operatorname{grad}\phi_k(V^k),V^{k+1}-V^k\right\rangle
\leq-\frac{1}{2\eta_k}\|V^{k+1}-V^k\|_F^2. \notag
\end{align}
Moreover, from $(V^{k+1})^\top V^{k+1}=(V^k)^\top V^k=I_c$, we obtain
\begin{align}
&& &\operatorname{sym}((V^k)^\top(V^{k+1}-V^k))
=-\frac{1}{2}(V^{k+1}-V^k)^\top(V^{k+1}-V^k). \label{stiefelidentitynew}
\end{align}
From Eq. (\ref{vgradient}),
$\nabla\phi_k(V^k)=\operatorname{grad}\phi_k(V^k)+V^kS^k$.
Therefore, Eq. (\ref{vprojectionineqnew}) and Eq. (\ref{stiefelidentitynew}) give
\begin{align}
&&\left\langle\nabla\phi_k(V^k),V^{k+1}-V^k\right\rangle
&=\left\langle\operatorname{grad}\phi_k(V^k),V^{k+1}-V^k\right\rangle
+\left\langle S^k,(V^k)^\top(V^{k+1}-V^k)\right\rangle \notag\\
&&&\leq-\frac{1}{2\eta_k}\|V^{k+1}-V^k\|_F^2
+\frac{\|S^k\|_2}{2}\|V^{k+1}-V^k\|_F^2 \notag\\
&&&\leq-\frac{1}{2}\left(
\frac{1}{\eta_k}-\|\nabla\phi_k(V^k)\|_F\right)
\|V^{k+1}-V^k\|_F^2. \label{vginnernew}
\end{align}
Since Eq. (\ref{vobjective}) is a quadratic function of $V$, we also have
\begin{align}
&&H(U^{k+1},V^{k+1})-H(U^{k+1},V^k)
&=\left\langle\nabla\phi_k(V^k),V^{k+1}-V^k\right\rangle
+\frac{\alpha}{2}\left\langle V^{k+1}-V^k,L(V^{k+1}-V^k)\right\rangle \notag\\
&&&\leq-\frac{1}{2}\left(
\frac{1}{\eta_k}-\|\nabla\phi_k(V^k)\|_F-\alpha\widehat L\right)
\|V^{k+1}-V^k\|_F^2. \label{vdescenttempnew}
\end{align}
From Eq. (\ref{stepsize}), we know that
\begin{align}
&& &\eta_k(\|\nabla\phi_k(V^k)\|_F+\alpha\widehat L)
\leq\theta. \notag
\end{align}
Therefore, from Eq. (\ref{vdescenttempnew}), we infer
\begin{align}
&&H(U^{k+1},V^{k+1})
&\leq H(U^{k+1},V^k)
-\frac{1-\theta}{2\eta_k}\|V^{k+1}-V^k\|_F^2. \label{vdescentnew}
\end{align}
All iterates generated by Algorithm \ref{PAHTR} are feasible. Thus, $J(z^k)=H(U^k,V^k)$. Adding Eq. (\ref{udescentnew}) and Eq. (\ref{vdescentnew}), we have
\begin{align}
&&J(z^{k+1})
&\leq J(z^k)-\frac{r-1}{2}\|U^{k+1}-U^k\|_F^2
-\frac{1-\theta}{2\eta_k}\|V^{k+1}-V^k\|_F^2 \notag\\
&&&\leq J(z^k)-\rho\|z^{k+1}-z^k\|_F^2, \label{suppdescentnew}
\end{align}
where
\begin{align}
&& &\rho=\min\left\{\frac{r-1}{2},
\frac{1-\theta}{2\eta_{\max}}\right\}>0. \notag
\end{align}
This shows that Theorem \ref{descenttheorem}(\romannumeral1) is true.

(\romannumeral2) Since $J\geq0$, summing Eq. (\ref{suppdescentnew}) yields
\begin{align}
&& &\sum_{k=0}^{\infty}\|z^{k+1}-z^k\|_F^2
\leq\frac{J(z^0)-\inf J}{\rho}<\infty,\qquad
\|z^{k+1}-z^k\|_F\rightarrow0. \notag
\end{align}
This means that Theorem \ref{descenttheorem}(\romannumeral2) is true.
\end{proof}

\subsection{Auxiliary properties of PAHTR}
Before proving the relative-error property, we establish several auxiliary properties of the sequence generated by Algorithm \ref{PAHTR}.
\begin{lemma}
\label{auxiliarylemma}
Let $\{z^k\}_{k\in\mathbb N}$ be a sequence generated by Algorithm \ref{PAHTR}.

(\romannumeral1) The sequence $\{z^k\}_{k\in\mathbb N}$ is bounded.

(\romannumeral2) There exists a positive constant $\eta_{\min}$ such that
\begin{align}
&& &\eta_k\geq\eta_{\min},\quad\forall k\in\mathbb N. \notag
\end{align}

(\romannumeral3) There exists a positive constant $\rho_R$ such that
\begin{align}
&& &\|\operatorname{grad}\phi_k(V^k)\|_F
\leq\rho_R\|V^{k+1}-V^k\|_F,\quad\forall k\in\mathbb N.
\label{polarstepboundnew}
\end{align}
\end{lemma}
\begin{proof}
(\romannumeral1)
The scale-fixing property in Theorem \ref{structurallemma}(\romannumeral3) eliminates the reciprocal scaling ambiguity between $U^k$ and $V^k$.
Every $V^k$ belongs to the compact Stiefel manifold.
From Theorem \ref{descenttheorem}, $\{z^k\}$ remains in the initial sublevel set of $J$.
The orthogonality constraint gives
\begin{align}
&&\|U^k(V^k)^\top\|_F^2
&=\operatorname{Tr}(U^k(V^k)^\top V^k(U^k)^\top)
=\|U^k\|_F^2. \notag
\end{align}
Therefore, $L\succeq0$ and $J(z^k)\leq J(z^0)$ yield
\begin{align}
&& &\|U^k\|_F
\leq\|X\|_F+\sqrt{2J(z^0)},\quad\forall k\in\mathbb N. \notag
\end{align}
Thus, the initial sublevel set is bounded on
$\mathcal C_s\times\mathcal M$, and $\{z^k\}_{k\in\mathbb N}$ is bounded.
This means that Lemma \ref{auxiliarylemma}(\romannumeral1) is true.

(\romannumeral2) From Lemma \ref{auxiliarylemma}(\romannumeral1), $\{U^k\}$ is bounded. Since $\mathcal M$ is compact, there exists a positive constant $M_\phi$ such that
\begin{align}
&& &\|\nabla\phi_k(V^k)\|_F+\alpha\widehat L
\leq M_\phi,\quad\forall k\in\mathbb N. \notag
\end{align}
Therefore, from Eq. (\ref{stepsize}), we have
\begin{align}
&& &\eta_k\geq
\min\left\{\eta_{\max},\frac{\theta}{M_\phi}\right\}
=:\eta_{\min}>0. \notag
\end{align}
This means that Lemma \ref{auxiliarylemma}(\romannumeral2) is true.

(\romannumeral3)
Since $\operatorname{grad}\phi_k(V^k)\in T_{V^k}\mathcal M$, we have
\begin{align}
&& &(V^k)^\top\operatorname{grad}\phi_k(V^k)
+\left(\operatorname{grad}\phi_k(V^k)\right)^\top V^k=0. \notag
\end{align}
Thus, Eq. (\ref{vupdate}) can be rewritten as
\begin{align}
&&V^{k+1}
&=(V^k-\eta_k\operatorname{grad}\phi_k(V^k))M^k,\notag\\
&&M^k
&=\left(I_c+\eta_k^2\left(\operatorname{grad}\phi_k(V^k)\right)^\top
\operatorname{grad}\phi_k(V^k)\right)^{-\frac{1}{2}}. \label{polarmatrixnew}
\end{align}
From Eq. (\ref{polarmatrixnew}), we infer
\begin{align}
&&V^{k+1}-V^k
&=V^k(M^k-I_c)-\eta_k\operatorname{grad}\phi_k(V^k)M^k. \notag
\end{align}
Since $M^k(M^k-I_c)$ is symmetric and $(V^k)^\top\operatorname{grad}\phi_k(V^k)$ is skew-symmetric, the two terms on the right-hand side are orthogonal. Therefore,
\begin{align}
&&\|V^{k+1}-V^k\|_F^2
&=\|M^k-I_c\|_F^2
+\eta_k^2\|\operatorname{grad}\phi_k(V^k)M^k\|_F^2 \notag\\
&&&\geq\eta_k^2\lambda_{\min}^2(M^k)
\|\operatorname{grad}\phi_k(V^k)\|_F^2. \label{polarstepidentitynew}
\end{align}
From Lemma \ref{auxiliarylemma}(\romannumeral1) and Eq. (\ref{vgradient}), $\{\operatorname{grad}\phi_k(V^k)\}$ is bounded. Let $\lambda_{\min}(M^k)$ denote the smallest eigenvalue of $M^k$. Since $\eta_k\leq\eta_{\max}$, there exists a positive constant $\kappa_R$ such that
\begin{align}
&& &\lambda_{\min}(M^k)
=\frac{1}{\sqrt{1+\eta_k^2\|\operatorname{grad}\phi_k(V^k)\|_2^2}}
\geq\frac{1}{\kappa_R}>0. \notag
\end{align}
Combining the above inequality, Eq. (\ref{polarstepidentitynew}), and Lemma \ref{auxiliarylemma}(\romannumeral2), we have
\begin{align}
&& &\|\operatorname{grad}\phi_k(V^k)\|_F
\leq\frac{\kappa_R}{\eta_{\min}}\|V^{k+1}-V^k\|_F. \notag
\end{align}
Therefore, Eq. (\ref{polarstepboundnew}) holds with $\rho_R=\frac{\kappa_R}{\eta_{\min}}$. This means that Lemma \ref{auxiliarylemma}(\romannumeral3) is true.
\end{proof}

\subsection{Global convergence}

Let $z'$ be the derived set of the sequence $\left\{z^{k}\right\}_{k \in \mathbb{N}}$ generated by Algorithm \ref{PAHTR}. Next, we prove the following lemma and theorem.
\begin{lemma}
\label{relativeerrorlemma}
Define
\begin{align}
&&f_U^{k+1}
&=\nabla_UH(U^{k+1},V^{k+1})
 -\nabla_UH(U^k,V^k) \notag\\
 && &-r(U^{k+1}-U^k), \notag\\
&&f_V^{k+1}
&=\operatorname{Proj}_{T_{V^{k+1}}\mathcal M}
 \left(\alpha LV^{k+1}-X^\top U^{k+1}\right). \notag
\end{align}
Let $f^{k+1}=(f_U^{k+1},f_V^{k+1})$, then there exists a positive constant $\rho_b$, independent of $k$, such that $f^{k+1}\in\partial J(z^{k+1})$ and
\begin{align}
&& &\|f^{k+1}\|_F\leq\rho_b\|z^{k+1}-z^k\|_F,
\quad\forall k\in\mathbb N. \label{relativeerror}
\end{align}
\end{lemma}

\begin{proof}
In this proof, $\partial_UJ$ and $\partial_VJ$ denote the limiting partial subdifferentials of $J$ with respect to $U$ and $V$, respectively.
From Proposition \ref{subdifferentialproperties}, we have
\begin{align}
&& &-\nabla_UH(U^k,V^k)-r(U^{k+1}-U^k)
\in N_{\mathcal C_s}(U^{k+1}). \label{unormalnew}
\end{align}
Define
\begin{align}
&&f_U^{k+1}
&=\nabla_UH(U^{k+1},V^{k+1})
-\nabla_UH(U^k,V^k)-r(U^{k+1}-U^k). \label{fudefinitionnew}
\end{align}
Then Eq. (\ref{unormalnew}) gives
\begin{align}
&& &f_U^{k+1}\in\partial_UJ(U^{k+1},V^{k+1}). \label{fusubgradientnew}
\end{align}
Thus, we infer
\begin{align}
&&\|f_U^{k+1}\|_F
&=\left\|(1-r)(U^{k+1}-U^k)-X(V^{k+1}-V^k)\right\|_F \notag\\
&&&\leq(r-1)\|U^{k+1}-U^k\|_F
+\|X\|_2\|V^{k+1}-V^k\|_F \notag\\
&&&\leq
\sqrt{(r-1)^2+\|X\|_2^2}
\sqrt{\|U^{k+1}-U^k\|_F^2+\|V^{k+1}-V^k\|_F^2}. \label{fuboundnew}
\end{align}

Next, for the $V$ block, define
\begin{align}
&&f_V^{k+1}
&=\operatorname{Proj}_{T_{V^{k+1}}\mathcal M}
\left(\alpha LV^{k+1}-X^\top U^{k+1}\right). \label{fvdefinitionnew}
\end{align}
The Euclidean gradient of $H$ with respect to $V$ is
\begin{align}
&& &\nabla_VH(U^{k+1},V^{k+1})
=V^{k+1}(U^{k+1})^\top U^{k+1}
-X^\top U^{k+1}+\alpha LV^{k+1}. \notag
\end{align}
Since $(U^{k+1})^\top U^{k+1}$ is symmetric, $V^{k+1}(U^{k+1})^\top U^{k+1}\in N_{V^{k+1}}\mathcal M$. From Definition \ref{stiefeldefinition} and Eq. (\ref{supptangentprojection}), the difference between the remaining Euclidean gradient and its tangent projection also belongs to $N_{V^{k+1}}\mathcal M$. Thus,
\begin{align}
&& &f_V^{k+1}\in\partial_VJ(U^{k+1},V^{k+1}). \label{fvsubgradientnew}
\end{align}
The mapping
$ (V,A)\mapsto\operatorname{Proj}_{T_V\mathcal M}(A)$
is smooth.
Lemma \ref{auxiliarylemma}(\romannumeral1) and the compactness of $\mathcal M$
show that its restriction to the compact closure of the sequence of arguments
used below is Lipschitz continuous.
Thus, there exists a positive constant $L_P$, independent of $k$, such that
\begin{align}
&&\|f_V^{k+1}-\operatorname{grad}\phi_k(V^k)\|_F
&\leq L_P\left(
\|V^{k+1}-V^k\|_F
+\alpha\|L(V^{k+1}-V^k)\|_F\right) \notag\\
&&&\leq L_P(1+\alpha\|L\|_2)
\|V^{k+1}-V^k\|_F,\quad\forall k\in\mathbb N. \notag
\end{align}
Consequently, Lemma \ref{auxiliarylemma}(\romannumeral3) gives
\begin{align}
&&\|f_V^{k+1}\|_F
&\leq
\left(L_P(1+\alpha\|L\|_2)+\rho_R\right)
\|V^{k+1}-V^k\|_F,\quad\forall k\in\mathbb N.
\label{fvboundnew}
\end{align}
Let $f^{k+1}=(f_U^{k+1},f_V^{k+1})$.
From Eq. (\ref{fusubgradientnew}), Eq. (\ref{fuboundnew}),
Eq. (\ref{fvsubgradientnew}), and Eq. (\ref{fvboundnew}),
there exists a positive constant $\rho_b$, independent of $k$, such that
\begin{align}
&& &f^{k+1}\in\partial J(z^{k+1}),\quad\forall k\in\mathbb N. \notag
\end{align}
Moreover,
\begin{align}
&&\|f^{k+1}\|_F
&\leq\|f_U^{k+1}\|_F+\|f_V^{k+1}\|_F \notag\\
&&&\leq\rho_b
\sqrt{\|U^{k+1}-U^k\|_F^2+\|V^{k+1}-V^k\|_F^2}
=\rho_b\|z^{k+1}-z^k\|_F,
\quad\forall k\in\mathbb N. \notag
\end{align}
This means that Lemma \ref{relativeerrorlemma} is true.
\end{proof}

\begin{theorem}
\label{t3}
(\romannumeral1) The sequence $\left\{z^{k}\right\}_{k \in \mathbb{N}}$ is bounded, and $z'$ is a nonempty compact set.

(\romannumeral2) $J$ is constant on $z'$.

(\romannumeral3) $z'\subseteq\operatorname{crit}J$, where $\operatorname{crit}J=\{z:0\in\partial J(z)\}$.
\end{theorem}

\begin{proof}
(\romannumeral1) From Lemma \ref{auxiliarylemma}(\romannumeral1),
$\{z^k\}_{k\in\mathbb N}$ is contained in a bounded subset of the finite-dimensional ambient space.
For every $K\in\mathbb N$, define the closure of the corresponding tail sequence as
\begin{align}
&& &\mathcal Z_K=\overline{\{z^k:k\geq K\}}. \notag
\end{align}
Each $\mathcal Z_K$ is nonempty and compact, and
\begin{align}
&& &\mathcal Z_{K+1}\subseteq\mathcal Z_K,\quad
z'=\bigcap_{K=0}^{\infty}\mathcal Z_K. \notag
\end{align}
The nested-compact-set property yields $z'\neq\emptyset$.
Since $z'$ is a closed subset of the compact set $\mathcal Z_0$, $z'$ is compact.

(\romannumeral2) From Theorem \ref{descenttheorem}, there exists $J^*\geq0$ such that
\begin{align}
&& &J(z^k)\downarrow J^*. \label{objectivevaluenew}
\end{align}
All iterates belong to the closed feasible set $\mathcal C_s\times\mathcal M$.
Hence, every $\bar z\in z'$ also belongs to $\mathcal C_s\times\mathcal M$.
Moreover, the restriction of the extended objective to this set satisfies
\begin{align}
&& &J|_{\mathcal C_s\times\mathcal M}
=H|_{\mathcal C_s\times\mathcal M},
\notag
\end{align}
which is continuous.
For any $\bar z\in z'$, there exists a subsequence
$\{z^{k_j}\}_{j\in\mathbb N}$ such that $z^{k_j}\rightarrow\bar z$.
Therefore,
\begin{align}
&&J(\bar z)
&=\lim_{j\rightarrow\infty}J(z^{k_j})
=J^*. \notag
\end{align}
Since $\bar z$ is arbitrary, we obtain $J|_{z'}\equiv J^*$.

(\romannumeral3) Let $\bar z\in z'$ and
$z^{k_j}\rightarrow\bar z$.
From Theorem \ref{descenttheorem}(\romannumeral2), we have
\begin{align}
&& &\|z^{k+1}-z^k\|_F\rightarrow0. \notag
\end{align}
Applying Lemma \ref{relativeerrorlemma} with $k=k_j-1$ gives
\begin{align}
&& &f^{k_j}\in\partial J(z^{k_j}), \notag\\
&& &\|f^{k_j}\|_F
\leq\rho_b\|z^{k_j}-z^{k_j-1}\|_F
\rightarrow0. \notag
\end{align}
Part (\romannumeral2) further gives
\begin{align}
&& &J(z^{k_j})\rightarrow J(\bar z). \notag
\end{align}
The graph of the limiting subdifferential is closed under this
$J$-attentive convergence. Hence,
\begin{align}
&& &(z^{k_j},f^{k_j})\rightarrow(\bar z,0),
\quad f^{k_j}\in\partial J(z^{k_j}), \notag\\
&& &0\in\partial J(\bar z). \notag
\end{align}
Thus, $z'\subseteq\operatorname{crit}J$.
This shows that Theorem \ref{t3} is true.
\end{proof}

Next, we prove the unconditional global convergence of the sequence generated by Algorithm \ref {PAHTR} to a critical point.

\begin{theorem}
\label{globaltheorem}
The entire sequence $\{z^k\}_{k\in\mathbb N}$ generated by Algorithm~\ref{PAHTR} has finite length and converges to a critical point $z^*$ of $J$, i.e.,
\begin{align}
 && &\sum_{k=0}^{\infty}\|z^{k+1}-z^k\|_F<\infty.
\end{align}
\end{theorem}

\begin{proof}
The smooth function $H$ is a polynomial. The set $\mathcal C_s$ is a finite union of closed nonnegative coordinate cones, and $\mathcal M$ is defined by polynomial equations. Hence, both $\mathcal C_s$ and $\mathcal M$ are semi-algebraic sets. Therefore, $J$ in Eq. (\ref{extendedmodel}) is a proper lower semicontinuous semi-algebraic function. From Definition \ref{semialgebraicdefinition}, $J$ is a Kurdyka--{\L}ojasiewicz function.
This semi-algebraic structure allows the uniform Kurdyka--{\L}ojasiewicz inequality to combine the sufficient-descent and relative-error properties.

Let $J^*=\lim_{k\rightarrow\infty}J(z^k)$.
If $J(z^{k_0})=J^*$ for some $k_0$, Eq. (\ref{suppdescentnew}) gives
$z^{k+1}=z^k$, $\forall k\geq k_0$, and the conclusion holds.
We next consider $J(z^k)>J^*$, $\forall k\in\mathbb N$.
The boundedness of $\{z^k\}_{k\in\mathbb N}$ and the definition of its derived set yield
\begin{align}
&& &\lim_{k\rightarrow\infty}\operatorname{dist}(z^k,z')=0. \label{distancetosetnew}
\end{align}
From Theorem \ref{t3}, $J|_{z'}\equiv J^*$.
Eqs. (\ref{objectivevaluenew}) and (\ref{distancetosetnew}) allow the
uniform Kurdyka--{\L}ojasiewicz property to be applied on $z'$.
Therefore, there exist $l\in\mathbb N$ and a desingularization function $\varphi$ such that
\begin{align}
&& &\varphi'(J(z^k)-J^*)
\operatorname{dist}(0,\partial J(z^k))\geq1,\quad\forall k\geq l.
\label{KL1new}
\end{align}
Since $\varphi$ is concave, we have
\begin{align}
&&\varphi(J(z^k)-J^*)-\varphi(J(z^{k+1})-J^*)
&\geq\varphi'(J(z^k)-J^*) \notag\\
&&&\quad\times(J(z^k)-J(z^{k+1})). \label{temp1new}
\end{align}
From Lemma \ref{relativeerrorlemma}, we infer
\begin{align}
&& &\operatorname{dist}(0,\partial J(z^k))
\leq\rho_b\|z^k-z^{k-1}\|_F. \label{glo1new}
\end{align}
Combining Eq. (\ref{KL1new}), Eq. (\ref{temp1new}), Eq. (\ref{glo1new}), and Theorem \ref{descenttheorem}, we obtain
\begin{align}
&& &\varphi(J(z^k)-J^*)-\varphi(J(z^{k+1})-J^*) \notag\\
&& &\geq
\frac{\rho\|z^{k+1}-z^k\|_F^2}
{\rho_b\|z^k-z^{k-1}\|_F}. \label{glo2new}
\end{align}
Let
\begin{align}
&&d_k&=\|z^{k+1}-z^k\|_F,\notag\\
&&\Phi_k&=\varphi(J(z^k)-J^*),\quad
C=\frac{\rho_b}{\rho}. \notag
\end{align}
From Eq. (\ref{glo2new}), $d_k^2\leq C(\Phi_k-\Phi_{k+1})d_{k-1}$. Using the fact that $2ab\leq a^2+b^2$, we have
\begin{align}
&& &2d_k\leq C(\Phi_k-\Phi_{k+1})+d_{k-1}. \label{finiteonenew}
\end{align}
Summing both sides of Eq. (\ref{finiteonenew}) from $k=l$ to $K$, we obtain
\begin{align}
&&2\sum_{k=l}^{K}d_k
&\leq C(\Phi_l-\Phi_{K+1})
+\sum_{k=l}^{K}d_{k-1} \notag\\
&&&=C(\Phi_l-\Phi_{K+1})+d_{l-1}
+\sum_{k=l}^{K}d_k-d_K.
\end{align}
This means
\begin{align}
&&\lim_{K\to \infty}\sum_{k=l}^{K}d_k&\leq \lim_{K\to \infty}(C(\Phi_l-\Phi_{K+1})-d_K+d_{l-1})\notag \\
&& &<\infty \label{glotemp0new}
\end{align}
Therefore, from Eq. (\ref{glotemp0new}), we have
\begin{align}
&& &\sum_{k=l}^{\infty}d_k
\leq C\Phi_l+d_{l-1}<\infty. \notag
\end{align}
Thus, we obtain
\begin{align}
&& &\sum_{k=0}^{\infty}\|z^{k+1}-z^k\|_F<\infty. \label{c7new}
\end{align}
This shows that
\begin{align}
&& \lim_{K\rightarrow \infty} \sup_{p \in \mathbb{N}}\|z^{K+p}-z^{K}\|_{F}&\leq \lim_{K\rightarrow \infty}\sum_{k=K}^{\infty} \|z^{k+1}-z^{k}\|_{F} \notag\\
&& &= 0.
\end{align}
Therefore, from the above formulation, we have
\begin{align}
&& &z^*\in z'\subseteq\operatorname{crit}J. \notag
\end{align}
This means that Theorem \ref{globaltheorem} is true.
\end{proof}

\subsection{Computational complexity analysis}
We also analyze the per-iteration computational complexity of PAHTR.
\begin{theorem}
\label{complexitytheorem}
Let $m=\operatorname{nnz}(L)$, where $\operatorname{nnz}(L)$ denotes the number of nonzero entries of $L$.
The per-iteration computational complexity of PAHTR is approximately
$\mathcal O\big(dnc+mc+nc^2+c^3+dc\log(dc)\big)$.
\end{theorem}

\begin{proof}
Let $m=\operatorname{nnz}(L)$, where $\operatorname{nnz}(L)$ denotes the number of nonzero entries of $L$. From Eq. (\ref{uupdate}), the computational complexity of $XV^k$ reaches $\mathcal O(dnc)$, while the nonnegative hard thresholding based on sorting reaches $\mathcal O(dc\log(dc))$. Therefore, the computational complexity of updating $U$ is
\begin{align}
&& &\mathcal O(dnc+dc\log(dc)). \label{utimenew}
\end{align}
For the $V$ block, computing $X^\top U^{k+1}$ and $LV^k$ in Eq. (\ref{vgradient}) reaches $\mathcal O(dnc)$ and $\mathcal O(mc)$, respectively. Computing $(V^k)^\top\nabla\phi_k(V^k)$ and the tangent projection reaches $\mathcal O(nc^2)$. The quantities in Eq. (\ref{stepsize}) have already been obtained when computing the gradient, and hence their additional cost is negligible. In Eq. (\ref{vupdate}), computing $(Y^k)^\top Y^k$ and multiplying the polar factor reach $\mathcal O(nc^2)$, while computing the inverse square root of a $c\times c$ matrix reaches $\mathcal O(c^3)$. Thus, the computational complexity of updating $V$ is
\begin{align}
&& &\mathcal O(dnc+mc+nc^2+c^3). \label{vtimenew}
\end{align}
The graph Laplacian is constructed once before the iterations. Therefore, from Eq. (\ref{utimenew}) and Eq. (\ref{vtimenew}), the per-iteration computational complexity of Algorithm \ref{PAHTR} is approximately estimated as
\begin{align}
&& &\mathcal O(dnc+mc+nc^2+c^3+dc\log(dc)). \notag
\end{align}
This means that Theorem \ref{complexitytheorem} is true.
\end{proof}

\section{Experiments}
\label{experimentsection}
All experiments in this section are run on this configuration: Intel(R) Core(TM) i5-13500H (2.60 GHz), RAM 16.0 GB, and Matlab 2021b.
We perform the experiments on two object classification datasets (FashionMNIST\footnote{\url{https://github.com/zalandoresearch/fashion-mnist}} \cite{xiao2017fashion} and USPS\footnote{\url{http://www.cad.zju.edu.cn/home/dengcai/Data/MLData.html}}), three face classification datasets (Yale\footnote{\url{https://cvc.cs.yale.edu/cvc/projects/yalefaces/yalefaces.html}} \cite{belhumeur1997eigenfaces}, Pixraw10P\footnote{\url{https://jundongl.github.io/scikit-feature/datasets.html}\label{featuredata}} \cite{li2017feature}, and UMIST\footnote{\url{https://cs.nyu.edu/home/people/in_memoriam/roweis/data.html}}), and one medical image classification dataset (OrganSMNIST\footnote{\url{https://github.com/MedMNIST/MedMNIST}} \cite{yang2023medmnist}).
Since FashionMNIST, USPS, and OrganSMNIST contain a large number of samples, we randomly select 100 samples from each class of these datasets.
We normalize the value of each sample to the range of 0 to 1.
The important information of these datasets is summarized in Table \ref{datatabel}.
Our code is publicly available at \url{https://github.com/Weifeng-Yang/GCOSNMF}.

\begin{table}[h]
\vspace{-0.2cm}
\centering
\small
\begin{tabular}{c c c c}
\toprule
Dataset & Sample size & Feature size & Classes\\
\midrule
FashionMNIST & 1000 & 784 & 10\\
Yale & 165 & 1024 & 15\\
Pixraw10P & 100 & 10000 & 10\\
USPS & 1000 & 256 & 10\\
UMIST & 575 & 644 & 20\\
OrganSMNIST & 1100 & 784 & 11\\
\bottomrule
\end{tabular}
\caption{Detailed statistics of the six datasets.}
\label{datatabel}
\vspace{-0.2cm}
\end{table}

\subsection{Baseline methods and evaluation metrics}
We first propose three transformation forms of GCOSNMF to test the effects of graph regularization and the $\ell_0$-norm constraint.
\begin{itemize}
    \item [1)] COSNMF: Cardinality-constrained orthogonal Semi-NMF method (GCOSNMF with $\alpha=0$).

    \item [2)] $\ell_1$-GCOSNMF: Graph-regularized sparse orthogonal Semi-NMF with $\ell_1$-norm regularization method. This method replaces the $\ell_0$-norm constraint in GCOSNMF with $\ell_1$-norm regularization.

    \item [3)] GOSNMF: Graph-regularized orthogonal Semi-NMF method without a sparsity constraint.
\end{itemize}
We set the graph parameter and other common parameters of these transformation forms to be the same as those of GCOSNMF.
The cardinality parameter of COSNMF is also the same as that of GCOSNMF, and we set the regularization parameter of $\ell_1$-GCOSNMF as $\lambda=1$. We also set $\epsilon=1e-5$.

Furthermore, we compare GCOSNMF and its transformation forms with the following methods.
\begin{itemize}
    \item [1)] K-means: A baseline unsupervised clustering method.

    \item [2)] Semi-NMF \cite{ding2010convex}: Semi-nonnegative matrix factorization (SNMF) method.

    \item [3)] DHGLpSNMF \cite{li2025deep}: Deep hypergraph regularized $L_p$ smooth SNMF method.

    \item [4)] GNMFOS \cite{li2025gnmfos}: Orthogonal-constrained graph nonnegative MF method. This method replaces exact orthogonality with a finite penalty term. Its iterates are not guaranteed to satisfy the original orthogonality constraint.

    \item [5)] Semi-GNMFSCV \cite{wang2026graph}: Graph regularized Semi-NMF method with an $\ell_1$-norm regularization.

    \item [6)] Semi-GNMFOSV \cite{li2026semignmfosv}: Semi-NMF method with graph regularization and an auxiliary orthogonal representation. This method introduces an auxiliary orthogonal representation and a finite consistency penalty. Its original factor is not guaranteed to satisfy exact orthogonality at any finite iteration.
\end{itemize}
All parameters involved in the above methods are optimally assigned or selected as suggested in the reference papers.
Except for K-means, all methods use K-means to cluster the extracted low-dimensional representation.
To mitigate the local convergence issue, for each run of K-means, we use ten K-means$++$ starts with at most 1000 iterations.
The initial factors of each method are generated according to its corresponding solver under the same prescribed random seed for each independent run.
We adopt three widely used metrics, i.e., clustering accuracy (ACC), adjusted Rand index (ARI), and normalized mutual information (NMI), to evaluate the clustering performance \cite{cai2011graph,yang2026graph}.
For these metrics, a larger value indicates better clustering performance.

\subsection{Clustering performance and ablation study}
We set $s=\lceil 0.65dc \rceil$ and $\alpha=300$ on all datasets.
Table \ref{clusteringtable} reports the average and standard deviation results of all methods over ten independent runs with different initial points.
From Table \ref{clusteringtable}, we can see that COSNMF outperforms the six baseline methods in most cases and even outperforms DHGLpSNMF, a deep Semi-NMF method, in all cases, demonstrating the effectiveness of combining directly controlled basis sparsity with cluster assignment structure through exact orthogonality.
$\ell_1$-GCOSNMF and GOSNMF both outperform all six baseline methods in all cases and outperform COSNMF on 17 of the 18 pairs, confirming the effectiveness of jointly incorporating cluster assignment structure and graph regularization.
Moreover, GCOSNMF achieves the best performance on all six datasets. The superior clustering results achieved by GCOSNMF demonstrate the advantages of graph regularization and the $\ell_0$-norm constraint.

\begin{table}[p]
\centering
\small
\belowrulesep=0pt\aboverulesep=0pt
\setlength{\tabcolsep}{1.6pt}
\renewcommand{\arraystretch}{1.12}
\begin{tabular}{l|ccc|ccc}
\toprule
\multirow{2}{*}{Method} & \multicolumn{3}{c|}{FashionMNIST} & \multicolumn{3}{c}{Yale}\\
\cline{2-4}\cline{5-7}
& ACC & ARI & NMI & ACC & ARI & NMI\\
\midrule
K-means & $0.518\pm0.015$ & $0.357\pm0.010$& $0.589\pm0.010$
& $0.363\pm0.006$ & $0.162\pm0.006$ & $0.434\pm0.006$\\

Semi-NMF & $0.541\pm0.017$ & $0.367\pm0.018$& $0.577\pm0.016$
& $0.392\pm0.015$ & $0.172\pm0.014$ & $0.454\pm0.014$\\

DHGLpSNMF & $0.555\pm0.019$ & $0.372\pm0.016$& $0.584\pm0.014$
& $0.403\pm0.023$ & $0.185\pm0.021$ & $0.463\pm0.021$\\

GNMFOS & $0.548\pm0.028$ & $0.376\pm0.021$& $0.587\pm0.012$
& $0.398\pm0.018$ & $0.182\pm0.018$ & $0.449\pm0.017$\\

Semi-GNMFSCV & $0.533\pm0.017$ & $0.351\pm0.018$& $0.554\pm0.013$
& $0.352\pm0.013$ & $0.154\pm0.014$ & $0.426\pm0.015$\\

Semi-GNMFOSV & $0.528\pm0.016$ & $0.344\pm0.018$& $0.551\pm0.014$
& $0.354\pm0.017$ & $0.157\pm0.016$ & $0.428\pm0.014$\\

COSNMF & $0.568\pm0.011$ & $0.392\pm0.008$& \textbf{0.604} $\pmb{\pm}$ \textbf{0.008}
& $0.418\pm0.017$ & $0.202\pm0.018$ & $0.478\pm0.017$\\

$\ell_1$-GCOSNMF & $0.600\pm0.011$ & $0.394\pm0.007$& $0.594\pm0.006$
& $0.431\pm0.006$ & $0.218\pm0.006$ & $0.486\pm0.006$\\

GOSNMF & $0.600\pm0.011$ & $0.393\pm0.007$ & $0.593\pm0.005$
& $0.428\pm0.005$ & $0.216\pm0.004$ & $0.485\pm0.004$\\

GCOSNMF & \textbf{0.609} $\pmb{\pm}$ \textbf{0.012} & \textbf{0.407} $\pmb{\pm}$ \textbf{0.008} & $0.599\pm0.007$
& \textbf{0.435} $\pmb{\pm}$ \textbf{0.004} & \textbf{0.222} $\pmb{\pm}$ \textbf{0.004} & \textbf{0.491} $\pmb{\pm}$ \textbf{0.003}\\
\bottomrule
\end{tabular}

\vspace{0.11cm}

\begin{tabular}{l|ccc|ccc}
\toprule
\multirow{2}{*}{Method} & \multicolumn{3}{c|}{Pixraw10P} & \multicolumn{3}{c}{USPS}\\
\cline{2-4}\cline{5-7}
& ACC & ARI & NMI & ACC & ARI & NMI\\
\midrule
K-means & $0.750\pm0.017$ & $0.656\pm0.017$ & $0.839\pm0.008$
& $0.660\pm0.023$ & $0.492\pm0.021$ & $0.644\pm0.014$\\

Semi-NMF & $0.800\pm0.020$ & $0.716\pm0.023$ & $0.860\pm0.013$
& $0.608\pm0.026$ & $0.430\pm0.027$ & $0.612\pm0.021$\\

DHGLpSNMF & $0.805\pm0.028$ & $0.728\pm0.033$ & $0.877\pm0.014$
& $0.627\pm0.023$ & $0.453\pm0.020$ & $0.637\pm0.013$\\

GNMFOS & $0.832\pm0.038$ & $0.758\pm0.043$ & $0.891\pm0.021$
& $0.619\pm0.024$ & $0.437\pm0.026$ & $0.626\pm0.019$\\

Semi-GNMFSCV & $0.868\pm0.025$ & $0.829\pm0.025$ & $0.897\pm0.010$
& $0.559\pm0.030$ & $0.392\pm0.033$ & $0.588\pm0.027$\\

Semi-GNMFOSV & $0.861\pm0.024$ & $0.820\pm0.022$ & $0.894\pm0.009$
& $0.555\pm0.030$ & $0.383\pm0.033$ & $0.580\pm0.030$\\

COSNMF & $0.878\pm0.058$ & $0.836\pm0.074$ & $0.923\pm0.052$
& $0.656\pm0.010$ & $0.483\pm0.013$ & $0.646\pm0.010$\\

$\ell_1$-GCOSNMF & $0.917\pm0.023$ & $0.871\pm0.022$ & $0.942\pm0.008$
& $0.719\pm0.016$ & $0.565\pm0.013$ & $0.708\pm0.009$\\

GOSNMF & $0.918\pm0.024$ & $0.872\pm0.024$ & $0.942\pm0.009$
& $0.717\pm0.016$ & $0.563\pm0.013$ & $0.705\pm0.009$\\

GCOSNMF & \textbf{0.924} $\pmb{\pm}$ \textbf{0.019} & \textbf{0.874} $\pmb{\pm}$ \textbf{0.018} & \textbf{0.946} $\pmb{\pm}$ \textbf{0.008}
& \textbf{0.723} $\pmb{\pm}$ \textbf{0.016} & \textbf{0.571} $\pmb{\pm}$ \textbf{0.014} & \textbf{0.715} $\pmb{\pm}$ \textbf{0.009}\\
\bottomrule
\end{tabular}

\vspace{0.11cm}

\begin{tabular}{l|ccc|ccc}
\toprule
\multirow{2}{*}{Method} & \multicolumn{3}{c|}{UMIST} & \multicolumn{3}{c}{OrganSMNIST}\\
\cline{2-4}\cline{5-7}
& ACC & ARI & NMI & ACC & ARI & NMI\\
\midrule
K-means & $0.404\pm0.006$ & $0.260\pm0.005$ & $0.590\pm0.004$
& $0.265\pm0.007$ & $0.082\pm0.004$ & $0.303\pm0.005$\\

Semi-NMF & $0.468\pm0.014$ & $0.322\pm0.015$ & $0.629\pm0.013$
& $0.283\pm0.011$ & $0.081\pm0.011$ & $0.273\pm0.022$\\

DHGLpSNMF & $0.454\pm0.015$ & $0.317\pm0.014$ & $0.625\pm0.011$
& $0.290\pm0.009$ & $0.084\pm0.006$ & $0.283\pm0.010$\\

GNMFOS & $0.403\pm0.016$ & $0.252\pm0.017$ & $0.584\pm0.015$
& $0.298\pm0.008$ & $0.102\pm0.006$ & $0.314\pm0.007$\\

Semi-GNMFSCV & $0.531\pm0.016$ & $0.389\pm0.023$ & $0.707\pm0.013$
& $0.340\pm0.011$ & $0.142\pm0.011$ & $0.350\pm0.014$\\

Semi-GNMFOSV & $0.533\pm0.022$ & $0.389\pm0.029$ & $0.707\pm0.015$
& $0.342\pm0.008$ & $0.142\pm0.010$ & $0.347\pm0.011$\\

COSNMF & $0.465\pm0.014$ & $0.328\pm0.015$ & $0.633\pm0.009$
& $0.328\pm0.008$ & $0.118\pm0.005$ & $0.324\pm0.008$\\

$\ell_1$-GCOSNMF & $0.566\pm0.009$ & $0.436\pm0.010$ & $0.715\pm0.006$
& $0.374\pm0.004$ & $0.153\pm0.004$ & $0.368\pm0.004$\\

GOSNMF & $0.563\pm0.011$ & $0.433\pm0.009$ & $0.713\pm0.006$
& $0.371\pm0.006$ & $0.152\pm0.007$ & $0.365\pm0.006$\\

GCOSNMF & \textbf{0.571} $\pmb{\pm}$ \textbf{0.013} & \textbf{0.443} $\pmb{\pm}$ \textbf{0.010} & \textbf{0.718} $\pmb{\pm}$ \textbf{0.005}
& \textbf{0.375} $\pmb{\pm}$ \textbf{0.008} & \textbf{0.154} $\pmb{\pm}$ \textbf{0.007} & \textbf{0.369} $\pmb{\pm}$ \textbf{0.005}\\
\bottomrule
\end{tabular}
\caption{Average and standard deviation results by all methods on datasets. The best performance is highlighted in bold.}
\label{clusteringtable}

\vspace{-0.2cm}
\end{table}

\subsection{Convergence behavior}
\begin{figure}[!h]
\centering
\includegraphics[width=0.80\columnwidth]{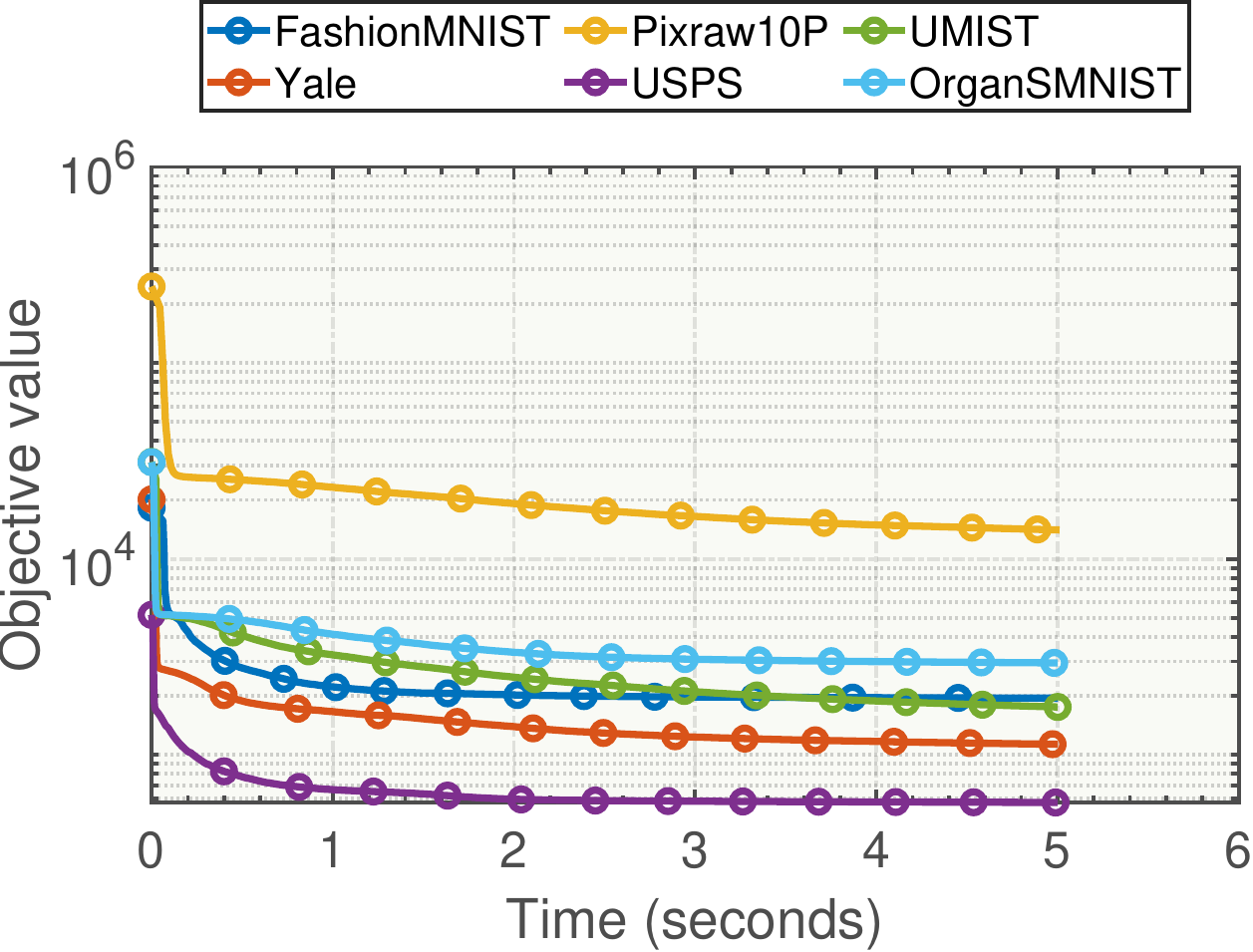}
\caption{Convergence curves of the PAHTR algorithm for solving GCOSNMF on six datasets.}
\label{convergencefigure}

\vspace{-0.0cm}
\end{figure}

We verify the convergence behavior of PAHTR by plotting the objective function value with respect to time.
Figure~\ref{convergencefigure} shows that the objective function values decrease monotonically on all six datasets, which is consistent with Theorem \ref{descenttheorem}.
These results further demonstrate that PAHTR can rapidly obtain a stable solution while maintaining the monotonic decrease of the objective function.

\subsection{Cluster-indicator alignment analysis}
\begin{figure}[!h]
\vspace{-0.2cm}
\centering
\small
\includegraphics[width=0.94\textwidth,height=0.30\textheight]{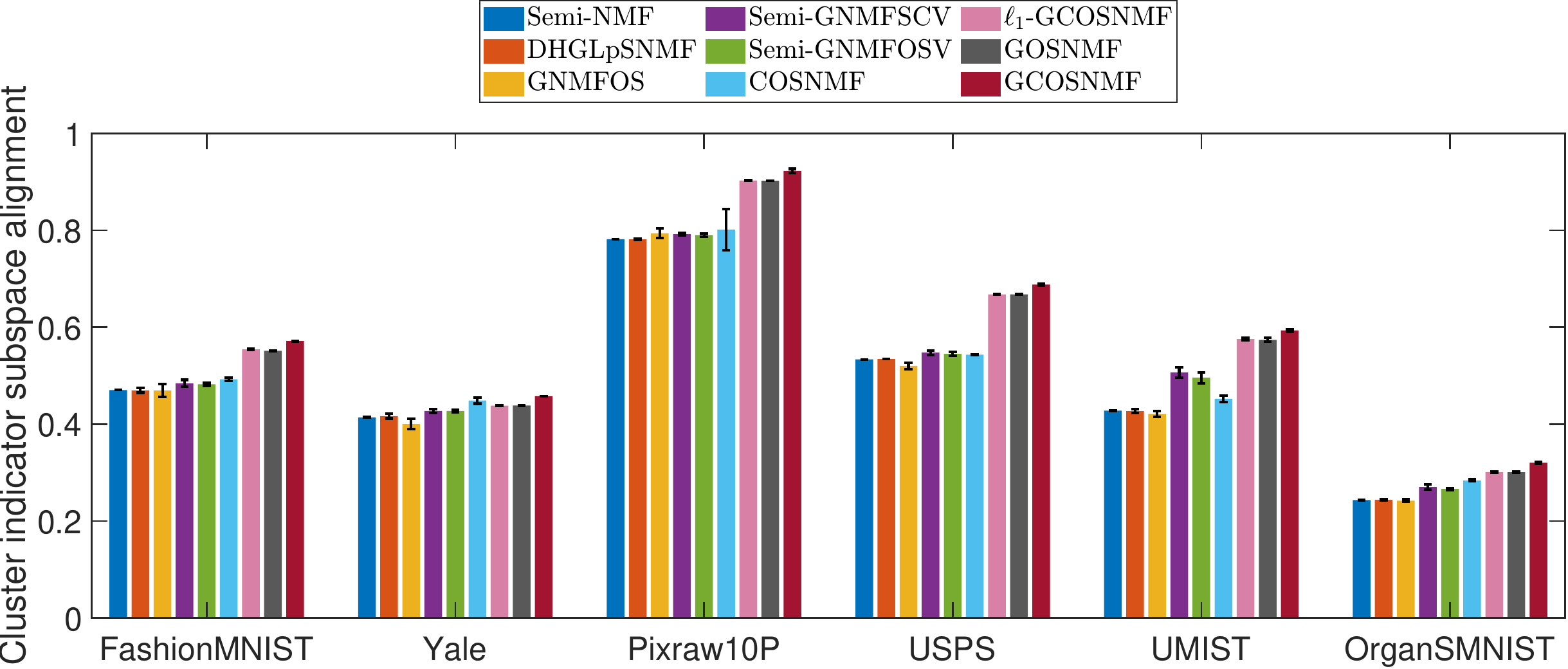}
\caption{Cluster-indicator subspace alignment on the six benchmark datasets.}
\label{alignmentfigure}
\vspace{-0.1cm}
\end{figure}

To directly evaluate the cluster assignment structure learned by each method, let $P$ be the ground-truth indicator matrix and let $Q_P$ and $Q_V$ be orthonormal bases of the column spaces of $P$ and $V$, respectively.
We use the rotation-invariant alignment score
\begin{align}
 \operatorname{Align}(V,P)=\frac{1}{c}\|Q_V^\top Q_P\|_F^2\in[0,1]. \label{alignscore}
\end{align}
A larger value means that the learned representation is closer to the cluster-indicator subspace.
This experiment directly evaluates whether the learned representation contains cluster assignment structure.
From Figure~\ref{alignmentfigure}, we can see that GCOSNMF achieves the highest alignment scores on the six datasets.
These results demonstrate that GCOSNMF learns a sparse representation closer to the cluster-indicator subspace, further confirming that incorporating cluster assignment structure into sparse feature extraction is an effective way to improve the discriminability of extracted features.

\subsection{Parameter settings}
For the parameter sensitivity analysis, the cardinality ratio is selected from
\begin{align}
\{0.1,0.3,0.5,0.6,0.65,0.7,0.8,0.9\}, \notag
\end{align}
and the graph parameter is selected from
\begin{align}
\{0.1,0.3,1,3,10,30,100,300,500,1000\}. \notag
\end{align}
From Theorem \ref{structurallemma}, we know that the factorization rank $c$ specifies the number of clusters and is therefore fixed to the number of classes rather than treated as a tunable parameter. Thus, we only vary $\alpha$ and $\frac{s}{dc}$ in this experiment.
\begin{figure}[H]
\centering
\includegraphics[width=\textwidth]{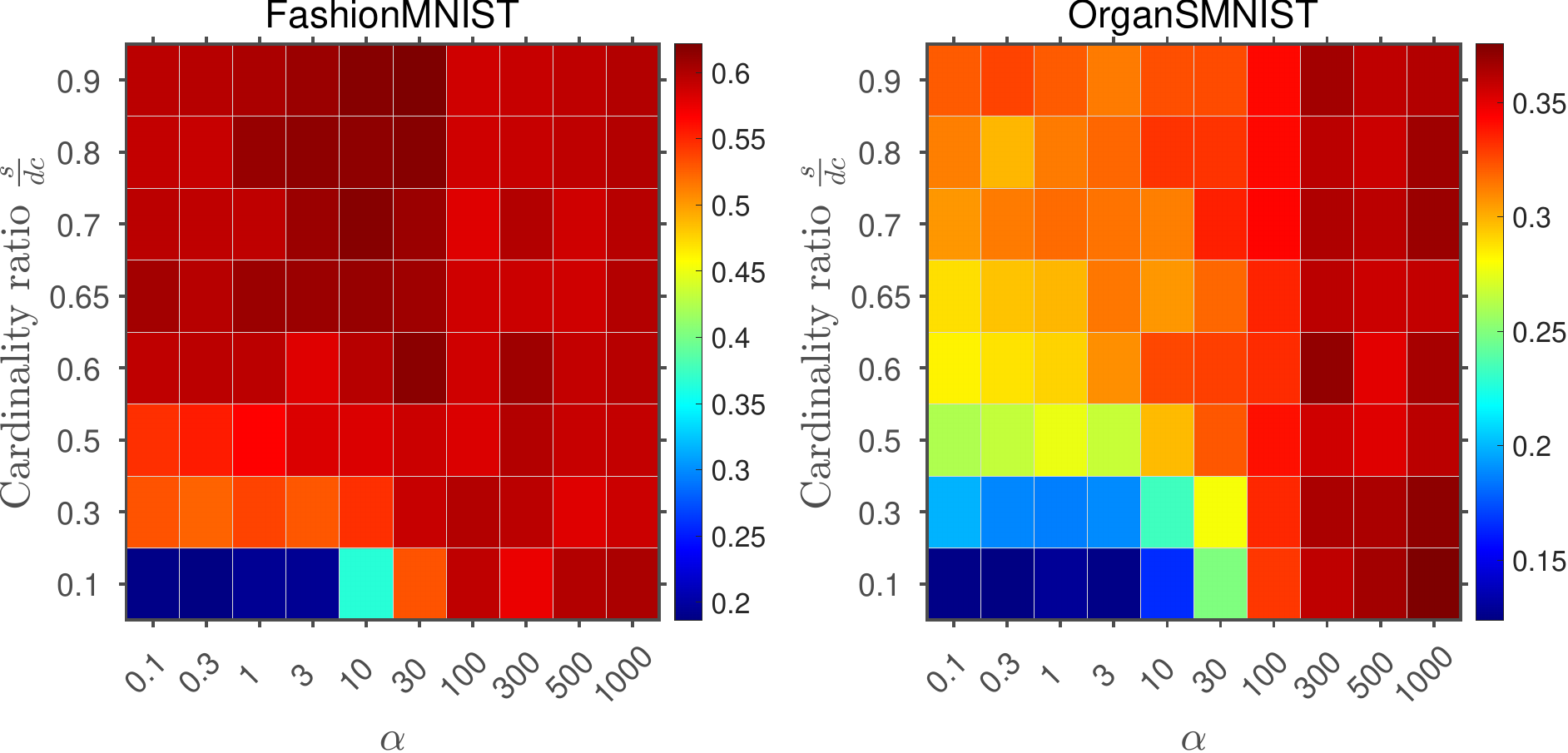}
\caption{Parameter sensitivity of GCOSNMF on FashionMNIST and OrganSMNIST.}
\label{parameterfigure}
\end{figure}
Figure~\ref{parameterfigure} reports the joint effects of the cardinality ratio and graph regularization parameter on clustering NMI. From Figure~\ref{parameterfigure}, we can see that the clustering NMI on both datasets is relatively low when $\frac{s}{dc}=0.1$ and $\alpha\leq3$, and increases significantly as $\alpha$ increases. This result shows that simultaneously retaining too few basis coefficients and assigning insufficient weight to manifold preservation reduces the discriminability of extracted features. GCOSNMF maintains relatively stable clustering performance over most parameter combinations on FashionMNIST, while OrganSMNIST is more sensitive to $\alpha$ and obtains consistently high NMI when $\alpha\geq300$. In particular, the common setting $\frac{s}{dc}=0.65$ and $\alpha=300$ lies in the high-NMI region on both datasets. Therefore, the common parameters achieve competitive clustering performance on different datasets without dataset-specific parameter selection.

\subsection{Stopping rule and running time}
For each iterative factorization method, let $\xi^k$ collect all its updated factors, the relative-change criterion is
\begin{align}
\frac{\|\xi^{k+1}-\xi^k\|_F}
{\max\{\|\xi^k\|_F,\epsilon\}}\leq10^{-5}, \notag
\end{align}
where $\epsilon=10^{-5}$ prevents division by zero. K-means is not governed by this iterative stopping rule. K-means uses K-means$++$ initialization, ten starts, and at most 1000 iterations.
\begin{figure}[H]
\centering
\includegraphics[width=\textwidth]{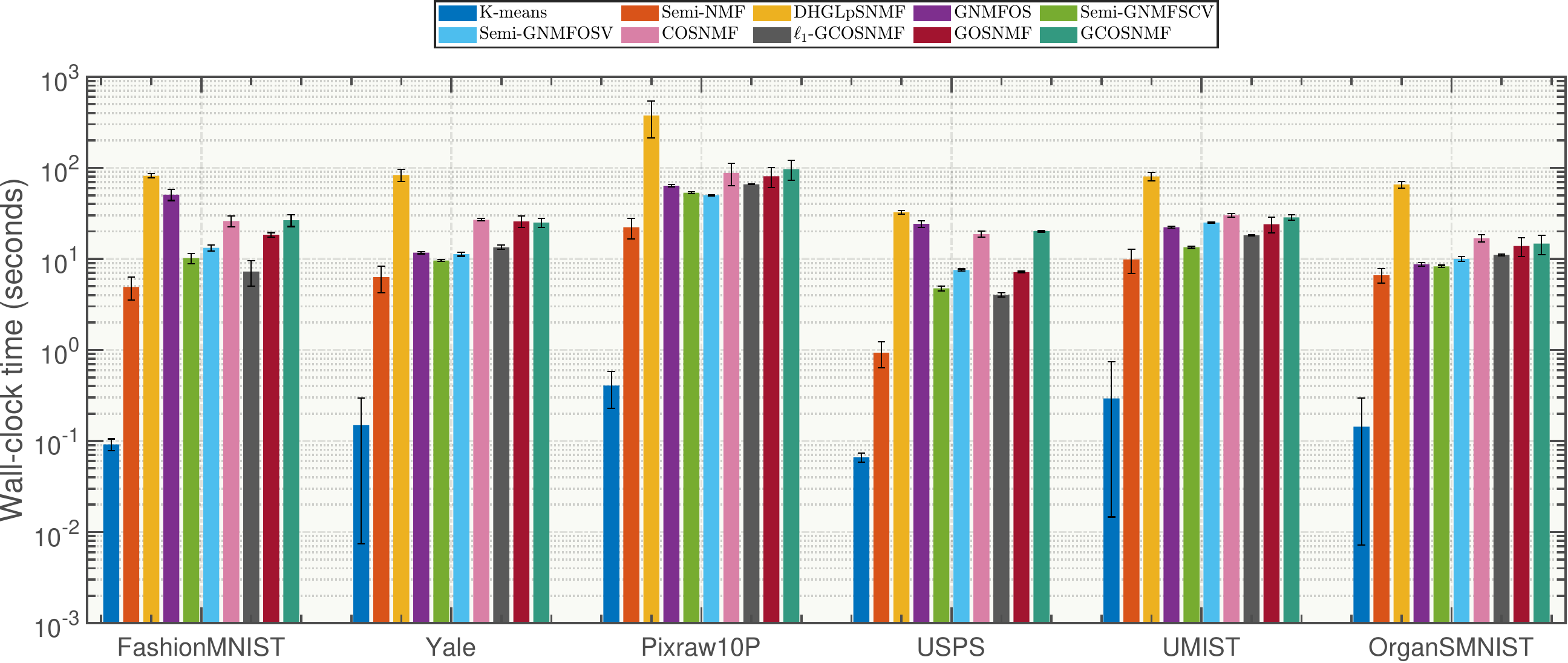}
\caption{Wall-clock time of all methods on the six benchmark datasets. Bars report the average over ten runs.}
\label{runtimefigure}
\end{figure}
Figure~\ref{runtimefigure} provides a direct comparison of the complete running-time results for all methods.
K-means requires the least running time on all six datasets because it directly assigns clusters without iterative matrix factorization.
Semi-NMF and several other shallow baselines also require less running time than GCOSNMF because their updates do not jointly handle the $\ell_0$-norm constraint, graph regularization, and exact orthogonality.
This lower computational cost does not yield better clustering performance, as Table~\ref{clusteringtable} shows that GCOSNMF achieves the best performance on all six datasets, and the ablation versions of GCOSNMF also achieve better performance than these baselines.
DHGLpSNMF requires $1.61$--$4.46$ times the running time of GCOSNMF because its deep factorization involves layer-wise pretraining, but GCOSNMF and its ablation versions always outperform DHGLpSNMF. More importantly, GCOSNMF and its ablation versions directly maintain the original orthogonality constraint at every iteration.

\subsection{Additional convergence verification}
In this subsection, we further investigate the stationarity measure and orthogonality error generated by PAHTR to verify its convergence behavior and the feasibility of the original orthogonality constraint.

\begin{figure}[!h]
\centering
\includegraphics[width=\columnwidth]{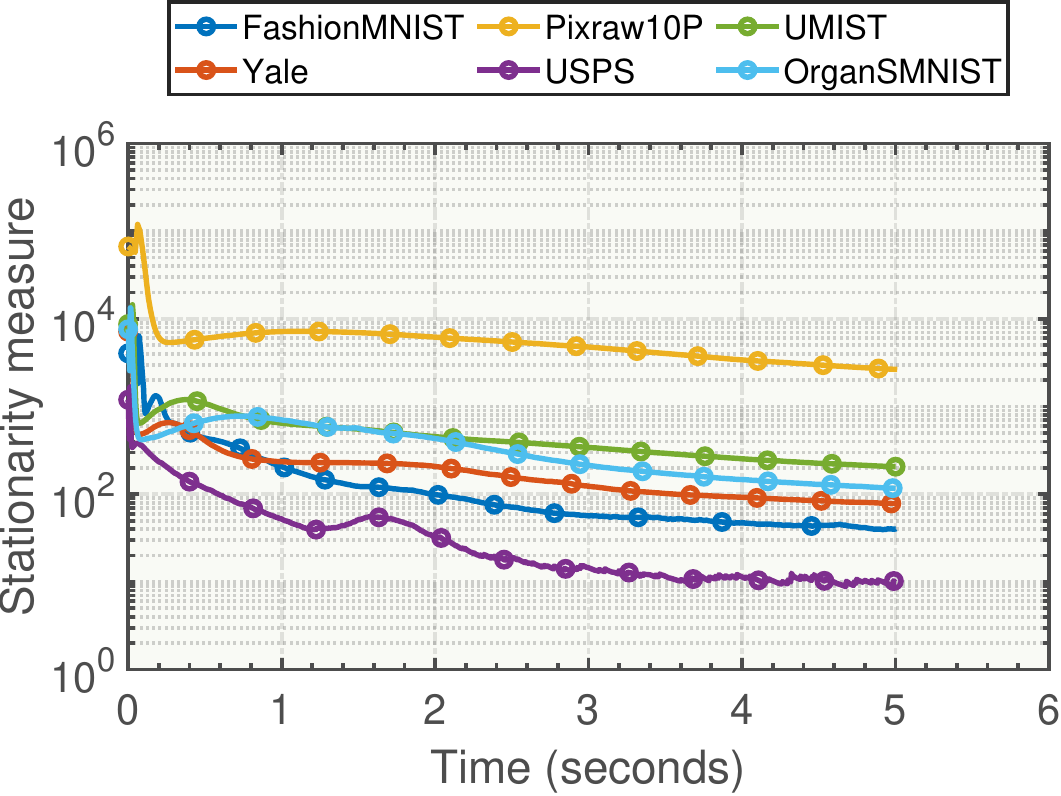}
\caption{Stationarity measures generated by PAHTR.}
\label{stationarityfigure}
\end{figure}

We define
\begin{align}
&& &\mathcal R(z^k)=
\left(
\left\|U^k-\mathcal H_s\left(U^k-\frac{1}{r}\nabla_UH(U^k,V^k)\right)\right\|_F^2
\right.\left.
+\left\|\operatorname{Proj}_{T_{V^k}\mathcal M}
\left(\alpha LV^k-X^\top U^k\right)\right\|_F^2
\right)^{\frac{1}{2}}. \notag
\end{align}
Here, $\mathcal R(z^k)$ is the fixed-point stationarity measure used in the implementation.
Figure~\ref{stationarityfigure} shows that $\mathcal R(z^k)$ decreases by 96.0\%--99.2\% on the six datasets within five seconds.

We further report the maximum orthogonality error over all recorded iterates to verify whether PAHTR preserves the feasibility of the original orthogonality constraint during optimization.
\begin{table}[!h]
\centering
\small
\begin{tabular}{l c}
\toprule
Dataset & $\max_k\|(V^k)^\top V^k-I_c\|_F$\\
\midrule
FashionMNIST & $8.16\times10^{-15}$\\
Yale & $1.07\times10^{-14}$\\
Pixraw10P & $6.46\times10^{-15}$\\
USPS & $7.36\times10^{-15}$\\
UMIST & $1.24\times10^{-14}$\\
OrganSMNIST & $7.82\times10^{-15}$\\
\bottomrule
\end{tabular}
\caption{Maximum orthogonality errors over all recorded PAHTR iterates on the six datasets.}
\label{orthogonalitytable}
\end{table}

From Table~\ref{orthogonalitytable}, we can see that the maximum orthogonality errors on all six datasets do not exceed $1.24\times10^{-14}$.
In exact arithmetic, Eq.~(\ref{vupdate}) yields $(V^{k+1})^\top V^{k+1}=I_c$.
In double-precision computation, the polar factor and orthogonality residual are evaluated using finitely represented floating-point operations, which introduce roundoff errors \cite{goldberg1991floating}.
Moreover, the singular vectors computed by numerical SVD are orthogonal only to working precision \cite{anderson1999lapack}.
Therefore, these nonzero residuals arise from floating-point roundoff rather than infeasible PAHTR updates.

\section{Conclusion}
In this paper, we proposed a novel GCOSNMF method for clustering.
Unlike existing sparse MF methods that promote sparsity independently of cluster assignment structure, GCOSNMF combines an $\ell_0$-norm constraint with exact orthogonality to construct a continuous relaxation of $\ell_0$-constrained K-means, thereby incorporating cluster assignment structure into sparse feature extraction.
Moreover, GCOSNMF employs graph regularization to preserve the intrinsic manifold structure of data, while exact orthogonality prevents factor rescaling from weakening the graph term.
Although GCOSNMF is a nonconvex, nonsmooth, and NP-hard problem, we proposed the PAHTR algorithm to directly solve the original GCOSNMF without relaxing the $\ell_0$-norm constraint or approximating the orthogonality constraint.
Furthermore, even without imposing any boundedness assumption, we established the unconditional global convergence of the entire sequence generated by PAHTR to a critical point and analyzed its per-iteration computational complexity.
Experimental results on six real-world benchmark datasets demonstrated that GCOSNMF outperforms several state-of-the-art methods for clustering.
We further investigated the parameter sensitivity and evaluated the running time of GCOSNMF.
Moreover, the convergence behavior, stationarity measure, orthogonality error, and cluster-indicator subspace alignment further validated the proposed method and algorithm.

\bibliographystyle{elsarticle-num}
\bibliography{references}
\end{document}